\documentclass[]{fairmeta}

\usepackage{amsmath}
\usepackage{amssymb}
\usepackage{tikz}
\usepackage{pgfplots}
\usetikzlibrary{positioning,arrows.meta,calc,fit,backgrounds}
\usepgfplotslibrary{groupplots}
\pgfplotsset{compat=1.18}

\definecolor{SFBlue}{HTML}{0064E0}
\definecolor{SFDark}{HTML}{1C2B33}
\definecolor{SFAmber}{HTML}{E29400}
\definecolor{SFTeal}{HTML}{00897B}
\definecolor{SFRed}{HTML}{D64545}
\definecolor{SFSlate}{HTML}{64748B}
\definecolor{SFGrid}{HTML}{CBD5E1}
\definecolor{SFLight}{HTML}{F1F4F7}
\definecolor{SFMidBlue}{HTML}{4D94F0}
\definecolor{SFMidGray}{HTML}{94A3B8}

\pgfplotsset{
  sf/axis/.style={
    width=\linewidth,height=68mm,
    axis lines=left,axis line style={draw=SFGrid,line width=0.6pt},
    ymajorgrids=true,grid style={draw=SFGrid,densely dotted,line width=0.5pt},
    tick align=outside,tick style={draw=SFGrid},
    tick label style={font=\scriptsize,text=SFDark},
    label style={font=\footnotesize,text=SFDark},
    xlabel style={align=center},
    title style={font=\footnotesize\bfseries,text=SFDark,align=center},
    scaled ticks=false,clip=false,
    legend style={font=\scriptsize,draw=SFGrid,fill=white,
      cells={anchor=west},inner sep=3pt,column sep=5pt},
    xticklabel style={align=center},
  },
  sf/blue line/.style={color=SFBlue,mark=*,line width=1.2pt,mark size=2pt},
  sf/amber line/.style={color=SFAmber,mark=square*,dashed,line width=1.2pt,mark size=2pt},
  sf/bar/.style={draw=none,mark=none,area legend},
  sf/errors/.style={
    error bars/y dir=both,error bars/y explicit,
    error bars/error bar style={draw=SFDark,line width=0.7pt},
    error bars/error mark options={draw=SFDark,mark size=2pt,line width=0.7pt},
  },
  sf/values/.style={
    point meta=y,nodes near coords={\pgfmathprintnumber[fixed,precision=2,fixed zerofill]{\pgfplotspointmeta}},
    every node near coord/.append style={font=\scriptsize},
  },
  sf/signed values/.style={
    point meta=y,nodes near coords={\pgfmathprintnumber[fixed,precision=2,fixed zerofill,showpos]{\pgfplotspointmeta}},
    every node near coord/.append style={font=\scriptsize},
  },
}
\tikzset{
  sf/box/.style={draw=SFBlue,fill=SFBlue!5,rounded corners=3pt,
    line width=0.8pt,align=center,font=\scriptsize,text=SFDark,inner sep=5pt},
  sf/arrow/.style={-{Latex[length=2mm,width=1.3mm]},draw=SFSlate,line width=0.8pt},
}

\title{Stem Fission: Source Separation Using Pre-learned Embeddings}

\author{Reuben Dunn}
\author{Labinot Polisi}
\author{Zhentian Qian}
\author{Jiahui Cheng}
\author{Gene-Ping Yang}

\affiliation{Meta}

\abstract{
Music source separation is conventionally formulated as a purely supervised learning problem, where models train on mixtures paired with ground-truth isolated stems. 
However, high-quality multitrack recordings with separated stems are scarce compared to the vast corpora of mixed audio available for self-supervised representation learning. 
We introduce \textbf{Stem Fission}, a music source separation architecture that conditions a separator on features extracted from a self-supervised music foundation model, PupuM2D, pre-trained on millions of songs without access to isolated stems.
Stem Fission bridges the gap between stem-labeled datasets and large-scale unlabeled music. 

We conduct systematic, single-variable ablation studies across conditioning backbones, encoder scale, spectral front ends, band counts, transformer geometry, temporal context, and more, isolating the design choices that govern separation performance. 
On the standard MUSDB18-HQ four-stem benchmark, our model achieves a \textbf{14.97~dB} average cSDR (15.30 vocals, 16.84 drums, 15.68 bass, 12.05 other; \textbf{14.48~dB} even under the strictest joint \texttt{museval} protocol), establishing a new state of the art across every stem that substantially exceeds all prior published academic baselines and commercial products.
}

\date{\today}
\correspondence{Reuben Dunn at \email{reubend@meta.com}}

\begin{document}

\maketitle

\section{Introduction}
\label{sec:intro}

Music source separation (MSS), in particular isolating individual musical stems such as vocals, drums, bass, and accompaniment from a stereo mixture, underpins modern music production, remixing, transcription, and audio accessibility~\citep{vincent2006performance, rafii2018overview, stoller2018wave,rouard2023htdemucs}. 
Over the past several years, discriminative spectrogram-domain transformers such as Band-Split RoFormer~\citep{lu2024bsroformer} and Mel-Band RoFormer~\citep{wang2023melbandroformer,wang2024melroformervocal} have pushed vocal separation quality on MUSDB18-HQ~\citep{rafii2019musdb18hq} from below 8~dB to over 13~dB SDR. 
Despite this rapid architectural progress, virtually all state-of-the-art separators are trained from scratch exclusively on stem-labeled data: they learn everything they know about musical timbre, harmony, vocal phrasing, and arrangement solely from songs for which ground-truth isolated stems exist.

This creates a fundamental data asymmetry. 
While millions of mixed commercial recordings are available for self-supervised music representation learning~\citep{won2024musicfm,li2024mert,pupum2d2026}, multitrack datasets with clean, isolated stems are orders of magnitude smaller. 
Even with private multi-track catalogs, a separator trained strictly from scratch on stems cannot match the breadth of musical genres, vocal styles, production aesthetics, and acoustic environments absorbed by a large self-supervised music foundation model.

In this work, we present \textbf{Stem Fission}, a music source separation framework that conditions a high-resolution Mel-Band RoFormer separator on frozen representations from a pre-trained music embedding model~\citep{pupum2d2026}. 
We are not the first to explore conditioning audio source separation on pre-trained embeddings: prior work has used pre-trained audio encoders as \emph{query} extractors for open-vocabulary or universal source separation~\citep{liu2023audiosep,watcharasupat2024banquet,ma2024clapsep}. 
In speech enhancement, self-supervised speech encoders have also been investigated~\citep{huang2022investigating,hung2022boosting},
but their low frame rate, collapsed frequency dimension, and lack of phase information limit high-fidelity waveform reconstruction.
Meanwhile, efforts to leverage unlabeled music mixtures for high-resolution separation have largely relied on semi-supervised pseudo-labeling~\citep{luo2023bsrnn} or self-supervised pre-training of the separator itself~\citep{chen2023pachubert}, while SoniDo~\citep{liao2025sonido} recently gained $+0.22$~dB vocal SDR over a capacity-matched control on MUSDB18 by conditioning HTDemucs on frozen foundation features.
Stem Fission more than doubles these conditioning gains---achieving well over $+1.0$~dB SDR on a 47M Mel-Band RoFormer baseline and $+0.73$~dB even on top of a stronger 57M SFC-RoFormer trained in a data-rich regime.

Our models are trained on a proprietary dataset of approximately 17,000 songs with full stems, which is larger than most academic datasets with the exception of Spleeter~\citep{hennequin2020spleeter} ($>24{,}000$ tracks; \citealp{pretet2019singing}).
Operating in this data-rich, foundation-conditioned regime overturns several classic heuristics from 100-song benchmarks~\citep{rafii2017musdb18}: cross-song stem remixing---which helps prevent overfitting in low-data regimes~\citep{jeon2024cacophony}---\emph{hurts} from-scratch training here, removing transformer dropout accelerates convergence and improves test SDR, and unlabeled pseudo-label self-training degrades performance. 
However, once the separator has converged on authentic mastered mixtures and been extended with 3-pass MIMO refinement~\citep{ikemiya2026mimo}, introducing stem-aware augmentation~\citep{uhlich2017improving, defossez2019music} as a \emph{late-stage curriculum phase} delivers a substantial additional gain.

Our main contributions are:
\begin{enumerate}
    \item \textbf{Pre-trained Embedding Conditioning for MSS:} Multi-layer, zero-initialized adapter injection of frozen, frequency-aware PupuM2D-Huge features produces large, controlled gains in 44.1~kHz stereo separation, strongly outperforming 1D frame-level encoders (MusicFM~\citep{won2024musicfm}, MOSS-Music~\citep{openmoss2026mossmusic}, ACE-Step 1.5 VAE~\citep{gong2026acestep15}) and multi-encoder ensembles (\cref{app:conditioning}).
    \item \textbf{Factorized Single-Variable Ablations:} Controlled, paired-bootstrap ablations isolating conditioning backbone, encoder scale, spectral front-end, mel band count, transformer geometry, temporal context, optimization recipe, data strategy, and iterative refinement (summarized in \cref{sec:ablations}, with full breakdowns in \cref{app:conditioning}--\cref{app:refinement}).
    \item \textbf{State-of-the-Art 4 Stem Results:} Across all four MUSDB18-HQ stems (with ``other'' computed simply as the mixture minus our vocals, drums, and bass estimates) Stem Fission achieves \textbf{14.97~dB} average cSDR (15.30 vocals, 16.84 drums, 15.68 bass, 12.05 other; \textbf{14.48~dB} under the strictest joint \texttt{museval} protocol), surpassing all prior published baselines and commercial products.
\end{enumerate}

\begin{figure*}[t]
    \centering
    \includegraphics[width=0.90\textwidth]{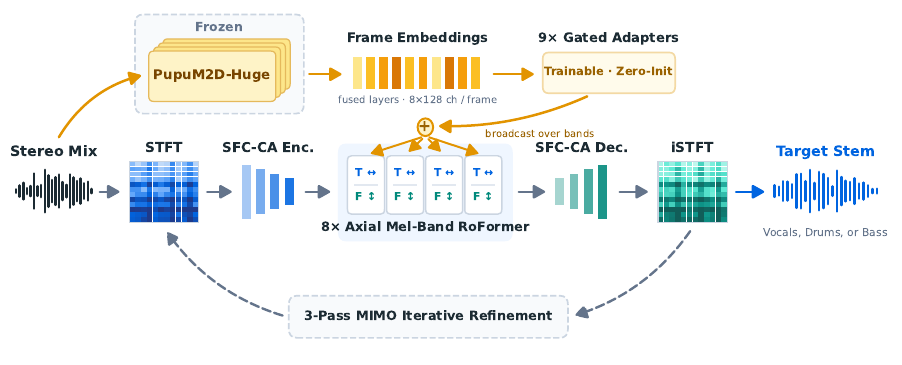}
    \caption{Overview of \textbf{Stem Fission}. A 44.1~kHz stereo mixture is transformed via STFT and processed by a 256-band SFC-CA Mel-Band RoFormer (8 axial stages, 57.4M trainable parameters) before complex masking and iSTFT. In parallel, frozen PupuM2D-Huge (840M parameters, pre-trained on $\sim$100k hours of unlabeled music) produces 8 frequency-band representations per frame that are concatenated into the channel dimension ($8 \times 128$), fused across all 33 hidden states by a trainable softmax, and injected at all 9 positions (before Stage 1 and after each of the 8 stages) via trainable zero-initialized gated MLP adapters (8.0M parameters), broadcast identically across all 256 band tokens per time frame. We train one model per stem (vocals, drums, bass; ``other'' is the residual) and add a 3-pass MIMO feedback loop in Stages 2--3.}
    \label{fig:architecture}
\end{figure*}

\section{Related Work}
\label{sec:related}

\paragraph{Supervised Music Source Separation.}

Most recent progress on music source separation comes from how separators model frequency, and in particular from frequency-band processing.
Early separators estimated magnitude masks, either treating the spectrogram as an image with local convolutions~\citep{jansson2017singing} or treating frames as a sequence with all frequencies flattened into one feature vector~\citep{uhlich2017improving,stoter2019openunmix}, and reused the mixture phase.
Phase was then addressed by complex-spectrogram models that estimate complex masks or decouple magnitude and phase~\citep{kong2021decoupling}, and by waveform models that learn their own filterbanks end to end~\citep{stoller2018wave,defossez2019music,luo2019convtasnet}.
Hybrid networks then combined both domains~\citep{yang2019crossdomain,defossez2021hybrid,rouard2023htdemucs}.

Band-split models~\citep{luo2023bsrnn,lu2024bsroformer,wang2023melbandroformer,wang2024melroformervocal} went further and treated frequency itself as a sequence: they encode each (mel-spaced) subband of the complex spectrogram into a token with its own projection and alternate sequence modeling over time and over bands~\citep{luo2020dprnn,wang2023tfgridnet,saijo2024tflocoformer}, so that distant frequencies such as harmonics interact directly.
Band-split models now report the strongest published MUSDB18-HQ vocal results, for example 12.1\,dB cSDR for Mel-RoFormer trained on MUSDB18 alone~\citep{wang2024melroformervocal}, and band-wise modeling has since been extended to subband time-domain representations~\citep{wu2026subroformer}.
Band-split tokens, however, come from fixed band boundaries, with per-band projections and mask estimators whose parameters grow linearly with the band count, which caps frequency resolution.
Spectral Feature Compression (SFC)~\citep{saijo2026sfc} instead learns the bands: learnable band queries cross-attend over all frequency bins, so the grouping of bins into band tokens adapts to the input rather than being fixed, and the band count can grow at almost no parameter cost; our separator builds on it (\cref{sec:abl_frontend_bands}).

\paragraph{Iterative Refinement.}
Separators can also be improved by refining their own estimates, either by reusing the separator or by adding a second network.
In the first family, iTDCN++ feeds first-stage estimates together with the mixture into a second separation network~\citep{kavalerov2019universal}, training-free multi-step inference re-blends the mixture with the previous estimate~\citep{zang2025blended}, and the MIMO extension~\citep{ikemiya2026mimo} passes all source estimates back through the same network with step embeddings under mixture consistency.
In the second family, \citet{karchkhadze2024dicose} refine a BS-RoFormer estimate with a diffusion model and distill it to a single step with consistency distillation.
Both trade additional inference passes for quality; we adopt MIMO and convert a converged single-pass separator into it with a function-preserving initialization (\cref{sec:method_training}).

\paragraph{Training Data and Pre-trained Representations.}
Supervised training data matters as much as architecture: the same Mel-RoFormer~\citep{wang2024melroformervocal} gains another 1.2\,dB when trained with 200 MoisesDB~\citep{pereira2023moisesdb} and 1,433 in-house songs in addition to MUSDB18 (12.1 to 13.3\,dB), yet even the strongest systems add fewer than two thousand songs (1,633 for this Mel-RoFormer, 800 for HT Demucs~\citep{rouard2023htdemucs}, and 450 for BS-RoFormer~\citep{lu2024bsroformer}), orders of magnitude fewer than the recorded music available without stems.
Cross-song remixing and data augmentation~\citep{uhlich2017improving,defossez2019music,jeon2024cacophony} are commonly used to compensate for this scarcity.

Music foundation models such as MERT~\citep{li2024mert}, MusicFM~\citep{won2024musicfm}, and PupuM2D~\citep{pupum2d2026} instead learn from this mixture-only audio, without labels.
These models have proven effective across music understanding tasks such as tagging, key detection, and beat and chord tracking, but in separation, pre-trained encoders have mostly served as query encoders that specify the target source, for example from a text prompt or an audio example~\citep{liu2023audiosep,watcharasupat2024banquet,ma2024clapsep}, or as frozen-feature probes that drive a lightweight separator to only about 5\,dB vocal SDR~\citep{li2024mert}, rather than as features that improve a strong separator.
The exception is SoniDo~\citep{liao2025sonido}, a generative music foundation model whose frozen features, fed into HT Demucs, gain 0.22\,dB vocal SDR over a capacity-matched control on MUSDB18, while CLAP~\citep{wu2023clap}, MusicGen~\citep{copet2023musicgen}, and Jukebox~\citep{dhariwal2020jukebox} features stayed below that control and destabilized training.
It remains open which kind of encoder helps and whether the benefit survives when the separator is strong and trained on far more stems; we answer both with a frozen self-supervised, frequency-aware encoder (\cref{sec:abl_backbone}).

\section{Method: Stem Fission}
\label{sec:method}

\subsection{Separator Backbone and Spectral Feature Compression}
\Cref{fig:architecture} illustrates the overall Stem Fission architecture. Stem Fission operates on 44.1~kHz stereo mixtures using a complex STFT ($n_{\text{fft}} = 2048$, hop $441$; 1,025 frequency bins at 100~Hz; 801 frames per 8~s crop). The backbone is a Mel-Band RoFormer~\citep{wang2023melbandroformer} with $L = 8$ axial transformer stages (width $d = 512$, 8 heads of dim 64, RoPE~\citep{su2024roformer}, $4\times$ FFN expansion) alternating time- and band-axis attention.

Instead of per-band projections and mask MLPs, we adopt Cross-Attention Spectral Feature Compression (SFC-CA)~\citep{saijo2026sfc}. A shared convolutional stem projects the complex stereo spectrum to internal width $d_{\text{sfc}} = 192$, $B = 256$ learnable band queries attend over all 1,025 STFT bins per frame (8 heads with learnable mel-initialized positional biases) followed by SwiGLU~\citep{shazeer2020glu} and projection to $d = 512$, and a symmetric 1,025-bin decoder predicts full-resolution complex masks. This front-end requires only 7.0M parameters (vs.\ $>100$M for band-split), resulting in a 57.4M-parameter unconditioned separator.

\subsection{Pre-trained Embedding Conditioning}
We condition the separator on frozen \textbf{PupuM2D-Huge}~\citep{pupum2d2026} (840M parameters, 32 transformer layers), a music-domain Masked Modeling Duo~\citep{niizumi2023m2d,niizumi2024m2d} pre-trained on approximately 100,000 hours of unlabeled music (on the order of 1.5 million songs)---roughly two orders of magnitude more audio than our $\sim$17,000-song supervised stem corpus. PupuM2D-Huge processes 24~kHz mono log-mel inputs at 25~Hz and retains 8 distinct frequency-band representations per frame rather than collapsing frequency into a 1D vector. For each 8~s crop: (1)~the frozen encoder runs in \texttt{bfloat16}, and each of its 33 hidden states (the patch embedding and all 32 blocks) is average-pooled to 128 channels per frequency band ($8 \times 128 = 1{,}024$ channels at 25~Hz); (2)~these features are linearly interpolated to the 100~Hz STFT grid; and (3)~at all 9 axial injection positions (before stage 1 and after each stage), a gated MLP adapter fuses the 33 separately layer-normalized states with its own learned per-channel softmax over layers~\citep{yang2021superb}, then projects them (hidden dim 512, depthwise temporal kernel 3) and adds the result to the band tokens. All adapter output gates are \textbf{zero-initialized}---following the gated residual conditioning design of Flamingo~\citep{alayrac2022flamingo} and ControlNet~\citep{zhang2023controlnet}---so the model starts identical to the unconditioned separator and adds only 8.0M trainable parameters (65.5M trainable total).

\subsection{Three-Stage Curriculum MIMO Training}
\label{sec:method_training}
Rather than training an iterative multi-pass separator with heavy augmentation from scratch, we train Stem Fission via a three-stage curriculum:

\paragraph{Stage 1: Single-Pass Base Pre-training (60 Epochs).}
We train one dedicated single-pass model per stem on authentic mastered mixtures (no remixing or stem-level augmentation) with waveform $L_1$ plus five-scale multi-resolution complex-STFT $L_1$ loss~\citep{lu2024bsroformer,wang2023melbandroformer}. Following our optimization ablations (\cref{sec:abl_recipe_data}), 2D hidden matrices use \textbf{Muon}~\citep{keller2024muon} (peak LR $6\times 10^{-4}$, 500-step warmup, cosine to $1\times 10^{-5}$) and other parameters use AdamW~\citep{loshchilov2019adamw}, with dropout disabled ($p = 0.0$), EMA decay $0.999$, and \texttt{torch.compile} on 8 H200 GPUs. Throughout this paper, one ``epoch'' denotes a fixed budget of 2,048 optimizer updates at global batch 48 (98,304 crops of 8~s, visiting $\sim$1.5k songs), so 60 epochs corresponds to roughly 5 full passes over the $\sim$17,000-song corpus.

\paragraph{Stage 2: Identity-Preserving MIMO Conversion and Clean Fine-Tuning (30 Epochs).}
Following Sony's MIMO framework~\citep{ikemiya2026mimo}, we convert the converged Stage 1 EMA checkpoint (epoch 60 for vocals/bass; epoch 45 for drums) into a 3-pass MIMO model via zero-initialized feedback projections and per-pass embeddings under mixture consistency (matching the single-pass base at step 0 to \texttt{float32} rounding), then fine-tune for 30 epochs on authentic mixtures (pass weights $1{:}2{:}3$, cosine LR $1.5\times 10^{-4} \to 1\times 10^{-5}$).\footnote{For vocals only, Stage 3 initialized from a 5-epoch stem-wise discriminator continuation of Stage 2 ($+0.03$~dB uSDR, not significant); drums and bass skip this step.}

\paragraph{Stage 3: Stem-Augmented MIMO Fine-Tuning (40 Epochs).}
Resuming weights, EMA, and optimizer state, we fine-tune for 40 epochs (1-epoch warmup $1\times 10^{-5} \to 1\times 10^{-4}$, cosine to $1\times 10^{-5}$) with 1--4 stem-aware augmentations per crop (probabilities $35/30/20/15\%$: per-source gain, EQ, compression, reverb, width/pan, offset, polarity, $\pm 5\%$ time-stretch, global gain, channel swap, and partial/full remix).

\paragraph{Why Staged Curriculum Training?}
We adopt this schedule for training efficiency: 3-pass MIMO adds $1.39\times$--$1.51\times$ per-step cost with little compute-matched gain in 5-epoch screens (\cref{sec:abl_refinement,app:refinement}), so we defer MIMO to Stage 2 ($+0.43$~dB uSDR on vocals); similarly, slower on-the-fly stem-aware augmentations are reserved for Stage 3 ($+0.27$~dB uSDR on vocals over Stage 2; four-stem Stage 1 $\to$ Final gains of $+1.25$~dB avg cSDR in \cref{app:fourstem}).

\section{Experimental Setup}
\label{sec:setup}

\paragraph{Training Dataset.}
All models are trained exclusively on a private dataset of approximately 17,000 songs with full ground-truth stems (44.1~kHz stereo, lossless) paired with their mastered mixtures. Unlike most prior papers, Stem Fission does \emph{not} train on any MUSDB18-HQ or MoisesDB~\citep{pereira2023moisesdb} tracks; all MUSDB18-HQ evaluations are strictly out-of-distribution with respect to the benchmark's training split. In Stages 1 and 2, training uses standard mixes only. Stage 3 uses mixes generated using augmentation along with normal mixes.

\begin{figure}[t]
    \centering
    \includegraphics[width=0.68\textwidth]{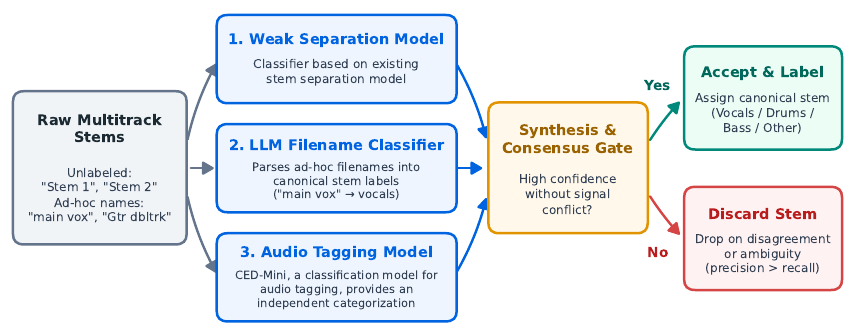}
    \caption{Three-signal multitrack data cleaning pipeline. Raw unlabeled or ad-hoc stems are evaluated independently by a classifier based on a weak separation model, an LLM filename classifier, and an audio tagging model (CED-Mini~\citep{dinkel2024ced}). High-confidence uncontested labels are accepted; any disagreement causes the stem to be discarded (precision over recall).}
    \label{fig:data_cleaning}
\end{figure}

\paragraph{Data Cleaning Pipeline.}
Raw multitrack catalogs rarely conform to a clean stem schema: files arrive either unlabeled (e.g., ``\texttt{Stem 1}'', ``\texttt{Stem 2}'') or with ad-hoc production names (e.g., ``\texttt{Gtr dbltrk rhythm}'' $\to$ rhythm guitar double-track $\to$ \texttt{other}; ``\texttt{main vox}'' $\to$ \texttt{vocals}). To map raw stems into canonical categories without contaminating training with mislabeled targets, we built a three-signal cleaning pipeline (\cref{fig:data_cleaning}) combining: (1)~a \textbf{four-way classifier trained on top of a stem separator checkpoint} from an earlier stage of our project to directly classify acoustic sources; (2)~an \textbf{LLM filename classifier} that parses free-form filenames into canonical stem labels; and (3)~\textbf{CED-Mini}~\citep{dinkel2024ced}, a lightweight ViT-based audio tagging model predicting instrument tags directly from the audio. We synthesize all three outputs through a precision-first consensus gate: high-confidence predictions from any source allow categorization when uncontested, whereas \emph{disagreements between signals cause the stem to be discarded}. At our supervised scale, we strongly prefer discarding ambiguous data over training on corrupted labels, as even a small fraction of mislabeled stems noticeably degrades separation quality.

\paragraph{Evaluation Benchmarks and Protocols.}
We evaluate on two unseen test sets: \textbf{MUSDB18-HQ Test}~\citep{rafii2019musdb18hq} (50 stereo tracks, out-of-distribution) and a \textbf{Private Eval Set} (176 tracks excluded from our private catalog, 105 with active vocals), using 8~s overlap-add inference without TTA. We train dedicated single-stem models for vocals, drums (including auxiliary percussion to match MUSDB18-HQ), and bass, computing ``other'' as the residual $\hat{s}_{\text{other}} = x - (\hat{s}_{\text{vocals}} + \hat{s}_{\text{drums}} + \hat{s}_{\text{bass}})$. For headline comparisons we report \texttt{museval} v0.4.1 chunk-wise \textbf{cSDR}~\citep{vincent2006performance,stoter2018sisec}. Because published codebases differ in how silent 1~s windows are dropped---\emph{each stem alone}~\citep{kim2025bsmamba2,wu2026subroformer} vs.\ \emph{all four jointly}~\citep{rouard2023htdemucs,saijo2026sfc}, while most papers~\citep{lu2024bsroformer,wang2024melroformervocal,tong2024scnet,luo2023bsrnn,hung2025moiseslight} omit this detail---we report Stem Fission under both (\cref{app:fourstem}). Ablations report whole-song mean \textbf{uSDR}~\citep{mitsufuji2022mdx} with 95\% song-cluster bootstrap CIs.

\section{Main Results}
\label{sec:results}

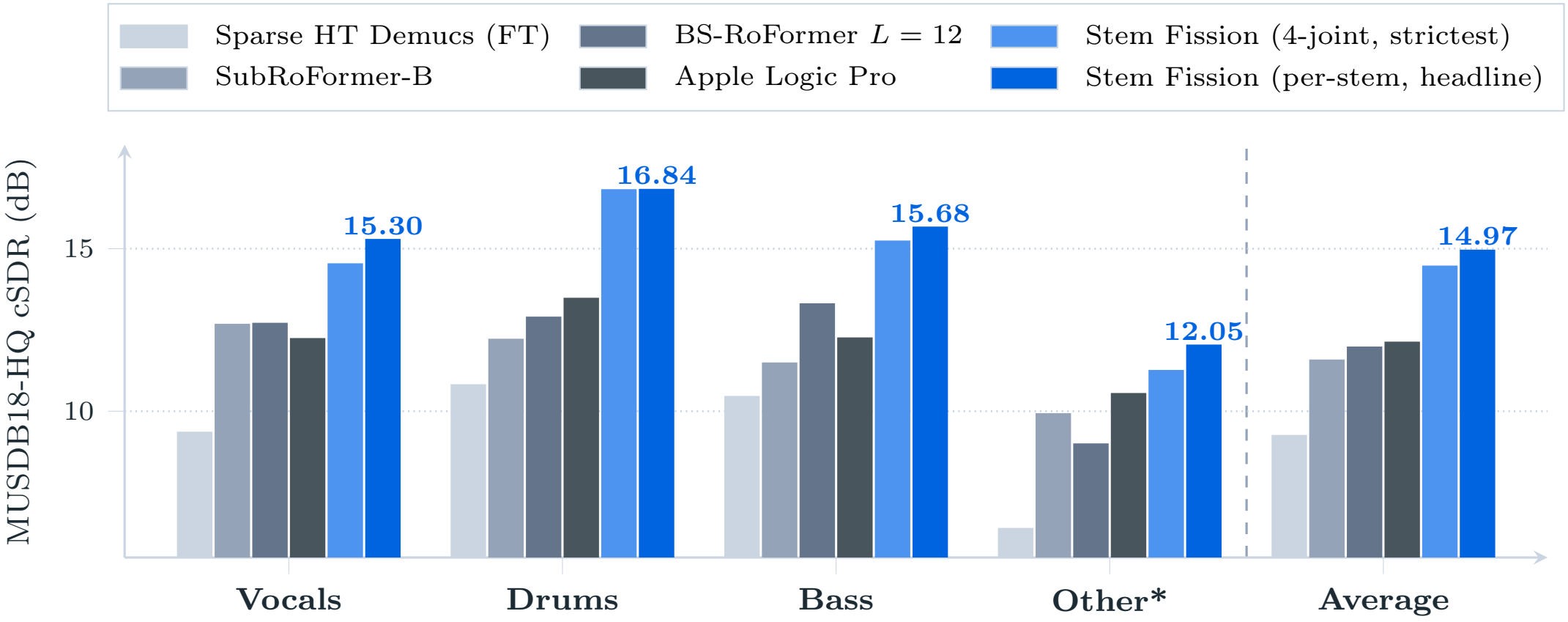
\begin{figure*}[t] 
    \centering
    \begin{tikzpicture}
\begin{axis}[
  sf/axis,width=0.87\columnwidth,ybar,height=0.32\columnwidth,
  ymin=5.5,ymax=18.2,xmin=-0.6,xmax=4.6,
  ylabel={MUSDB18-HQ cSDR (dB)},
  xtick={0,1,2,3,4},
  xticklabels={Vocals,Drums,Bass,Other*,Average},
  xticklabel style={font=\footnotesize\bfseries},
  legend columns=2,
  transpose legend,
  legend style={
    at={(0.5,1.08)},anchor=south,
    font=\scriptsize,cells={anchor=west},
  },
]

\addplot[sf/bar,draw=none,fill=SFGrid,bar width=3.2mm,bar shift=-8.5mm]
coordinates {(0,9.37) (1,10.83) (2,10.47) (3,6.41) (4,9.27)};
\addlegendentry{Sparse HT Demucs (FT)}

\addplot[sf/bar,draw=none,fill=SFMidGray,bar width=3.2mm,bar shift=-5.1mm]
coordinates {(0,12.69) (1,12.23) (2,11.50) (3,9.94) (4,11.59)};
\addlegendentry{SubRoFormer-B}

\addplot[sf/bar,draw=none,fill=SFSlate,bar width=3.2mm,bar shift=-1.7mm]
coordinates {(0,12.72) (1,12.91) (2,13.32) (3,9.01) (4,11.99)};
\addlegendentry{BS-RoFormer $L=12$}

\addplot[sf/bar,draw=none,fill=SFDark!80,bar width=3.2mm,bar shift=1.7mm]
coordinates {(0,12.25) (1,13.49) (2,12.27) (3,10.56) (4,12.14)};
\addlegendentry{Apple Logic Pro}

\addplot[sf/bar,draw=none,fill=SFMidBlue,bar width=3.2mm,bar shift=5.1mm]
coordinates {(0,14.55) (1,16.83) (2,15.25) (3,11.27) (4,14.48)};
\addlegendentry{Stem Fission (4-joint, strictest)}

\addplot[
  sf/bar,draw=none,fill=SFBlue,
  bar width=3.2mm,bar shift=8.5mm,
  sf/values,
  every node near coord/.append style={
    text=SFBlue,font=\scriptsize\bfseries\boldmath,
    fill=none,inner sep=1pt,
  },
]
coordinates {(0,15.30) (1,16.84) (2,15.68) (3,12.05) (4,14.97)};
\addlegendentry{Stem Fission (per-stem, headline)}

\begin{scope}[on background layer]
  \draw[draw=SFMidGray,dashed,line width=0.6pt]
    (axis cs:3.5,5.5) -- (axis cs:3.5,18.2);
\end{scope}

\end{axis}
\end{tikzpicture}
    \caption{Four-stem MUSDB18-HQ cSDR (dB, 50 test tracks) comparing prior published baselines against \textbf{Stem Fission} under both the \emph{each stem alone} protocol (14.97~dB avg) and the strictest \emph{all four jointly} protocol (14.48~dB avg). *For Stem Fission (as well as BS-RoFormer L=12), ``Other'' is computed as the residual mixture minus vocals, drums, and bass.}
    \label{fig:sota}
\end{figure*}

\Cref{fig:sota} and \cref{tab:main_results} present our four-stem MUSDB18-HQ results. Under \emph{each stem alone}, Stem Fission reaches \textbf{14.97~dB} average cSDR, exceeding BS-RoFormer L=12 by \textbf{$+2.98$~dB}, Apple Logic Pro 13.0.1 by \textbf{$+2.83$~dB}, and iZotope Photon (4 Stem Ultra) by \textbf{$+3.15$~dB}. Under the strictest \emph{all four jointly} protocol (\textbf{14.48~dB} avg), Stem Fission still leads every published and commercial system on every stem ($+2.76$~dB over Logic Pro's 11.72~dB and $+3.08$~dB over Photon's 11.40~dB). Our residual ``other'' stem (12.05~dB) also exceeds every prior ``other'' estimate by $+1.49$--$3.04$~dB. Full uSDR (13.52~dB avg vs.\ 11.23 Logic Pro / 10.87 Photon), SI-SDR, L1-SNR, Stage 1 $\to$ Final deltas ($+1.25$~dB avg cSDR), and BSS Eval v4 SIR/SAR/ISR appear in \cref{app:fourstem}.

\begin{table*}[t]
    \centering
    \footnotesize
    \setlength{\tabcolsep}{4pt}
    \begin{NiceTabular}{l l c c c c c}
    \CodeBefore
    \rectanglecolor{metabg}{13-1}{14-7}
    \Body
    \toprule
    \textbf{System} & {\normalfont\ttfamily museval}\ \textbf{Protocol} & \textbf{Vocals} & \textbf{Drums} & \textbf{Bass} & \textbf{Other} & \textbf{Avg.} \\
    \midrule
    Spleeter (4-stem MWF)~\citep{hennequin2020spleeter}$^\S$ & all 4 jointly & 6.86 & 6.71 & 5.51 & 4.55 & 5.91 \\
    Sparse HT Demucs (FT)~\citep{rouard2023htdemucs} & all 4 jointly & 9.37 & 10.83 & 10.47 & 6.41 & 9.27 \\
    BSRNN + Semi-Sup.~\citep{luo2023bsrnn} & undisclosed & 10.47 & 10.15 & 8.16 & 7.08 & 8.97 \\
    SCNet-Large~\citep{tong2024scnet} & undisclosed & 11.10 & 11.23 & 9.86 & 7.51 & 9.92 \\
    ACE Studio (Commercial) & each stem alone$^\dagger$ & 11.67 & 10.93 & 11.83 & 9.26 & 10.92 \\
    SubRoFormer-B~\citep{wu2026subroformer} & each stem alone & 12.69 & 12.23 & 11.50 & 9.94 & 11.59 \\
    AudioShake (Commercial)~\citep{audioshake2025blog} & undisclosed* & 13.5* & 12.1* & 11.9* & 9.2* & 11.68* \\
    iZotope Photon (Commercial)$^\ddagger$ & each stem alone & 12.06 & 13.03 & 12.02 & 10.19 & 11.82 \\
    BS-RoFormer L=12~\citep{lu2024bsroformer} & undisclosed & 12.72 & 12.91 & 13.32 & 9.01 & 11.99 \\
    Apple Logic Pro 13.0.1 (Commercial) & each stem alone & 12.25 & 13.49 & 12.27 & 10.56 & 12.14 \\
    Mel-RoFormer (All-Data)~\citep{wang2024melroformervocal} & undisclosed & 13.29 & --- & --- & --- & --- \\
    \midrule
    \textbf{Stem Fission (Ours)} & \textbf{all 4 jointly (strictest)} & 14.55 & 16.83 & 15.25 & 11.27 & 14.48 \\
    \textbf{Stem Fission (Ours)} & \textbf{each stem alone} & \textbf{15.30} & \textbf{16.84} & \textbf{15.68} & \textbf{12.05} & \textbf{14.97} \\
    \bottomrule
    \end{NiceTabular}
    \caption{Four-stem cSDR (dB) on MUSDB18-HQ test (50 songs). Apple Logic Pro 13.0.1 Stem Splitter and iZotope Photon were scored directly with the exact same \texttt{museval} v0.4.1 code as Stem Fission (under \emph{all 4 jointly}, they score 11.72 and 11.40~dB avg vs.\ Stem Fission's 14.48~dB). Stem Fission (like BS-RoFormer L=12) computes ``Other'' as the residual $\text{mix} - (\text{vocals} + \text{drums} + \text{bass})$, and trains with zero MUSDB18-HQ or MoisesDB tracks. *AudioShake figures are vendor-reported at \url{https://www.audioshake.ai/compare} without a disclosed metric or protocol (average computed from the four reported stem scores). $^\dagger$Scored by \citet{wu2026subroformer} from lossy Opus exports using their per-stem evaluator. $^\ddagger$Evaluated using the ``4 Stem Ultra'' model inside iZotope Photon. $^\S$Evaluated on MUSDB18~\citep{rafii2017musdb18} (compressed).}
    \label{tab:main_results}
\end{table*}

\subsection{Blind Human Listening Study}
\label{sec:listening_test}
Because SDR does not always track human perceptual quality~\citep{cano2016evaluation,torcoli2021objective,jaffe2025bakeoff}, we conducted a blind vocal-separation listening study: 11 participants each rated 30 randomized 10~s clips across 10 songs (R\&B, Folk, Pop, Rock, Dance) and three unlabeled systems---Demucs (\texttt{htdemucs\_ft}, v4; \citealp{rouard2023htdemucs}), Stem Fission, and ground-truth isolated vocals (330 ratings; 110/system)---on a 1--5 star scale for (1)~absence of artifacts (warbling, metallic/underwater sound, glitches, distortion), (2)~absence of bleed, and (3)~overall naturalness.

\begin{figure}[t]
    \centering
    \includegraphics[width=0.58\textwidth]{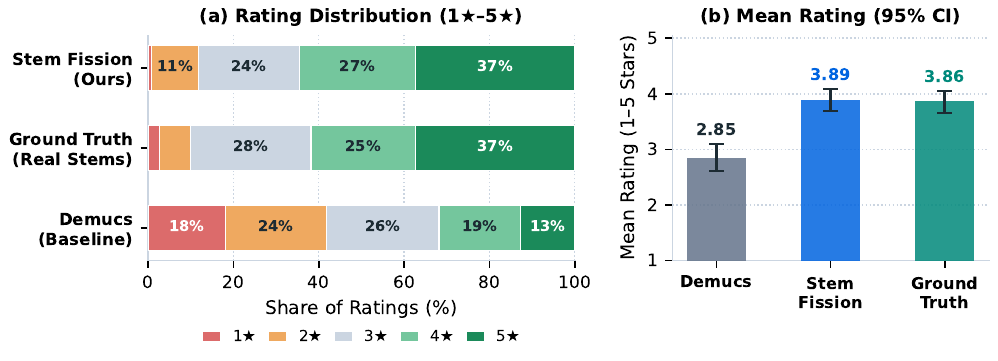}
    \caption{Blind human listening study ratings (1--5 stars; $N = 330$ ratings from 11 listeners across 10 songs, 110 ratings per system). (a)~Discrete rating distribution (1--5 star proportions): 65\% of Stem Fission clips earn 4--5 stars (matching ground truth's 62\%), versus 32\% for Demucs. (b)~Mean rating with 95\% bootstrap CIs: Stem Fission ($3.89$) strongly outperforms Demucs ($2.85$, paired Wilcoxon $p = 1.3\times 10^{-11}$) and is statistically indistinguishable from ground-truth isolated stems ($3.86$, $p = 0.85$).}
    \label{fig:listening_test}
\end{figure}

\Cref{fig:listening_test} shows \textbf{Stem Fission} (mean \textbf{3.89}, SD 1.06) beats \textbf{Demucs} (\textbf{2.85}, SD 1.29) by \textbf{$+1.05$ stars} (95\% CI $[+0.81, +1.28]$, Wilcoxon $p = 1.3\times 10^{-11}$, participant $p = 0.0039$; 70/31/9 W/T/L) and matches \textbf{ground truth} (\textbf{3.86}, SD 1.09; $+0.03$ stars, CI $[-0.15, +0.21]$, $p = 0.85$; 30/47/33 W/T/L). While 330 ratings on 10~s clips cannot prove exact identity, Stem Fission delivers practical vocal quality on par with real stems.

\section{Key Ablation Studies}
\label{sec:ablations}

We isolate every design axis in controlled single-variable \textbf{vocal separation} ablations (15-epoch / 30,720-update budget for architecture and conditioning; 5-epoch screens on the 65.5M SFC-256 w512 + PupuM2D-Huge reference for recipe, data, and refinement; complete tables and secondary figures appear in \cref{app:conditioning}--\cref{app:refinement}).

\paragraph{Pre-trained Conditioning Backbone and Scale.}
\label{sec:abl_backbone}
On a fixed 46.7M 60-band Mel-Band RoFormer (15 epochs), every frozen encoder improves vocal separation for modest compute ($-1\%$ to $+22\%$ GPU-hours; \cref{fig:abl_backbone,tab:abl_backbone}). ACE-Step 1.5 VAE gains the least ($+0.36$ / $+0.29$~dB MUSDB / Private Eval), suggesting musical semantics matter more than waveform reconstruction; among 1D encoders, MusicFM beats MOSS-Music and ensembling adds little. \textbf{PupuM2D} delivers $+1.06$--$1.23$~dB (MUSDB) and $+1.02$--$1.16$~dB (Private Eval), likely aided by preserving 8 frequency bands per frame (though training data, objective, and size also differ). Scaling Large $\to$ Huge helps on both benchmarks, whereas Giant regresses on Private Eval ($-0.20$~dB; \cref{fig:abl_enc_scale,tab:abl_enc_scale}). A frozen \textbf{random-init PupuM2D-Huge} (matched seed 43) recovers only $+0.20$ / $+0.12$~dB and trails pre-trained PupuM2D-Huge by 0.96 / 0.98~dB (9.00 / 8.25 vs.\ 9.96 / 9.22~dB; \cref{tab:abl_random_seeds}), confirming pre-training drives most of the gain; test-time MusicFM (30~s ctx) interventions confirm reliance on the embeddings (8.47 $\to$ 0.95~dB wrong-song; $-0.02$~dB zeroed). Across three seeds (42--44), PupuM2D-Huge gains $+1.20 \pm 0.04$ / $+1.14 \pm 0.03$~dB (mean $\pm$ SD), and on our 57.4M SFC-256 w512 separator it still adds $+0.73$ / $+0.37$~dB ($+0.36$~dB on MUSDB without one outlier).

\paragraph{Spectral Front-End, Band Count, Geometry, and Context.}
\label{sec:abl_frontend_bands}
Cross-Attention SFC~\citep{saijo2026sfc} beats Band-Split at every matched configuration with $2.4$--$6.4\times$ fewer parameters ($+0.92$~dB at 60 bands to $+1.81$~dB at 256 bands; \cref{app:arch}, \cref{fig:abl_bands_fe,tab:abl_frontend}). Band-Split saturates after 128 bands, whereas SFC scales strongly through 256 bands before saturating at 368 bands (\cref{tab:abl_bands}). Further ablations (\cref{app:arch,app:context}, \cref{fig:abl_geom,fig:abl_context,tab:abl_geom,tab:abl_alt_arch,tab:abl_context}) show: (1)~SFC internal width should scale with transformer width ($d_{\text{sfc}} = 192$ at w512); (2)~w512/i192 slightly beats 12 layers at 256 bands (n.s.); (3)~alternative backbones/heads (Magnitude/Phase SFC, stereo $2\times 2$ head, BS-Locoformer, BSMamba2, SCNet) tie or trail; and (4)~30~s crops or whole-song memory (even oracle clean vocals) offer $<0.15$~dB headroom.

\paragraph{Data-Rich Regime: Optimization Recipe and Augmentation.}
\label{sec:abl_recipe_data}
On our $\sim$17,000-song corpus, several standard 100-song defaults behaved differently in our 5-epoch screens (\cref{app:recipe_data}, \cref{fig:abl_recipe_ref,tab:abl_recipe,tab:abl_data}). Adding EMA~\citep{polyak1992ema}, turning off dropout ($p = 0.1 \to 0.0$), and doubling the peak learning rate ($3\times 10^{-4} \to 6\times 10^{-4}$; $4\times$ overshot) each helped and stacked almost additively to $+0.74$ / $+0.71$~dB at $0.88\times$ step time. Replacing our reconstruction objective with L1-SNR loss hurt validation, whereas enabling \texttt{torch.compile} sped up 8-GPU training by $2.17$--$2.34\times$ and cut peak memory by $25$--$28\%$. For data strategy, from-scratch cross-song remixing degraded performance (in contrast to low-data studies~\citep{jeon2024cacophony}), pseudo-label self-training trailed supervised continuation, and target-quality filtering~\citep{flowgrpo2026} was dropped because it excluded quiet vocals; by contrast, applying stem-aware augmentation for 40 epochs in Stage 3 improved vocals to \textbf{15.05~dB uSDR / 15.30~dB cSDR}.

\paragraph{Iterative Refinement and Curriculum MIMO.}
\label{sec:abl_refinement}
From-scratch 3-pass MIMO gains $+0.55$--$0.57$~dB at equal steps (epoch 5) but costs $1.39\times$--$1.51\times$ per step and barely beats single-pass at matched compute (\cref{app:refinement}, \cref{tab:abl_refinement}); carried drafts and training-free blended re-runs~\citep{zang2025blended} fail. Converting the converged base model adds $+0.43$~dB uSDR on vocals (Stage 2) plus $+0.27$~dB in Stage 3 (\cref{fig:abl_recipe_ref}b; four-stem gains in \cref{app:fourstem}), and across 1--4 inference passes on our final models (\cref{tab:abl_mimo_passes}), avg cSDR progresses $14.06 \to 14.84 \to 14.97 \to 15.01$~dB ($+0.91$~dB for 3 vs.\ 1 pass; pass 4 n.s.).

\section{Discussion and Limitations}
\label{sec:limitations}

\paragraph{Inference Speed}
Our design choices prioritized separation quality over inference speed. As a result, our model's inference is far slower than most other models. Separating all 4 stems from a 3 minute song takes 26.4 seconds on an NVIDIA B300 GPU (a real time factor of 6.8x). The same setup on a NVIDIA RTX PRO 6000 GPU takes 71.8 seconds (a real time factor of 2.5x). 

\paragraph{Single-Seed Ablations.}
Most ablations ran once and CIs reflect song-to-song variance only; our 3-seed 47M rerun puts 15-epoch seed SD at 0.03--0.04~dB (unmeasured for 5-epoch screens or larger models; \cref{tab:abl_random_seeds}), so we act only on large multi-benchmark gains.

\paragraph{Residual ``Other'' Stem.}
Computing ``other'' as $\text{mix} - \text{sum}$ avoids a fourth model and beats prior ``other'' baselines by $+1.33$--$2.11$~dB, though it inherits errors on tracks where ``other'' is quiet (\cref{app:fourstem}).

\section{Conclusion}
\label{sec:conclusion}

We introduced \textbf{Stem Fission}, conditioning a 256-band SFC Mel-Band RoFormer on frozen PupuM2D-Huge embeddings with a three-stage curriculum MIMO recipe. On MUSDB18-HQ, Stem Fission achieves \textbf{14.97~dB} average four-stem cSDR (15.30 vocals, 16.84 drums, 15.68 bass, 12.05 residual other; \textbf{14.48~dB} under the strictest joint \texttt{museval} protocol), surpassing all prior published and commercial systems on every stem and matching ground-truth vocal ratings in blind human evaluation. 

\clearpage
\bibliographystyle{assets/plainnat}
\bibliography{paper}

\clearpage
\beginappendix

\section{Conditioning Backbone, Encoder Scale, and Causality}
\label{app:conditioning}

\begin{figure}[htbp]
    \centering
    \begingroup
\pgfplotsset{
  sf/errors/.append style={
    error bars/error mark options={
      rotate=90,draw=SFDark,mark size=2pt,line width=0.7pt,
    },
  },
}

\begin{tikzpicture}
\begin{axis}[
  sf/axis,width=0.8\columnwidth,ybar,height=0.37\columnwidth,
  ymin=0,ymax=1.62,xmin=-0.6,xmax=6.6,
ytick={0.0,0.2,0.4,0.6,0.8,1.0,1.2,1.4,1.6},
yticklabels={0.0,0.2,0.4,0.6,0.8,1.0,1.2,1.4,1.6},
  ylabel={$\Delta$uSDR vs. Unconditioned Control (dB)},
  xtick={0,1,2,3,4,5,6},
  xticklabels={
    {ACE-Step\\VAE (84M)},{MOSS-Music\\(644M)},{MusicFM\\(330M)},
    {MusicFM +\\MOSS},{All Three\\Combined},
    {PupuM2D\\Large (403M)},{PupuM2D\\Huge (840M)}
  },
  legend columns=2,
  legend style={at={(0.5,1.06)},anchor=south},
]

\addplot+[sf/bar,fill=SFBlue,bar width=5.5mm,bar shift=-2.9mm,sf/errors]
table[x=x,y=y,
  y error minus expr=\thisrow{y}-\thisrow{lo},
  y error plus expr=\thisrow{hi}-\thisrow{y}] {
x y lo hi
0 0.36 0.28 0.44
1 0.59 0.48 0.70
2 0.68 0.53 0.88
3 0.78 0.62 1.00
4 0.74 0.58 0.94
5 1.06 0.82 1.31
6 1.23 1.06 1.45
};
\addlegendentry{MUSDB18-HQ (50 songs)}

\addplot+[sf/bar,fill=SFAmber,bar width=5.5mm,bar shift=2.9mm,sf/errors]
table[x=x,y=y,
  y error minus expr=\thisrow{y}-\thisrow{lo},
  y error plus expr=\thisrow{hi}-\thisrow{y}] {
x y lo hi
0 0.29 0.16 0.43
1 0.26 0.08 0.43
2 0.35 0.20 0.50
3 0.30 0.11 0.49
4 0.40 0.21 0.59
5 1.02 0.86 1.19
6 1.16 0.97 1.36
};
\addlegendentry{Private Eval (105 vocal songs)}

\draw[SFMidGray,dashed] (axis cs:2.5,0) -- (axis cs:2.5,1.62);
\draw[SFMidGray,dashed] (axis cs:4.5,0) -- (axis cs:4.5,1.62);
\node[font=\scriptsize,text=SFSlate] at (axis cs:1,1.53) {1D Frame Encoders};
\node[font=\scriptsize,text=SFSlate] at (axis cs:3.5,1.53) {Multi-Encoder};
\node[font=\scriptsize\bfseries,text=SFBlue] at (axis cs:5.5,1.53) {2D Freq.-Aware};

\end{axis}
\end{tikzpicture}
\endgroup
    \caption{Paired $\Delta$uSDR (dB, 95\% bootstrap CIs) over the unconditioned 47M baseline across frozen pre-trained encoders (8~s crops, 15 epochs). Frequency-aware PupuM2D outperforms all 1D encoders and multi-encoder ensembles.}
    \label{fig:abl_backbone}
\end{figure}
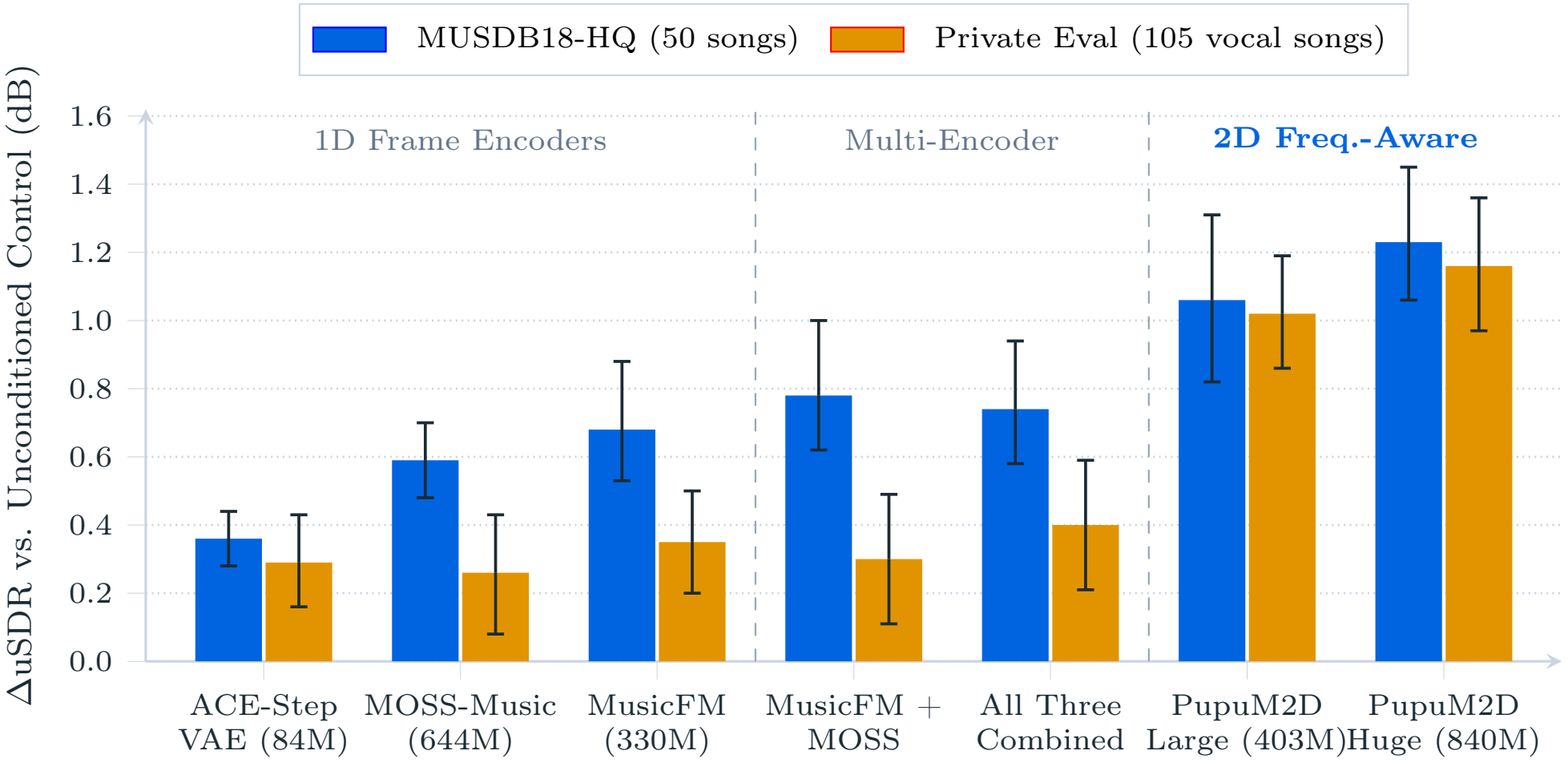

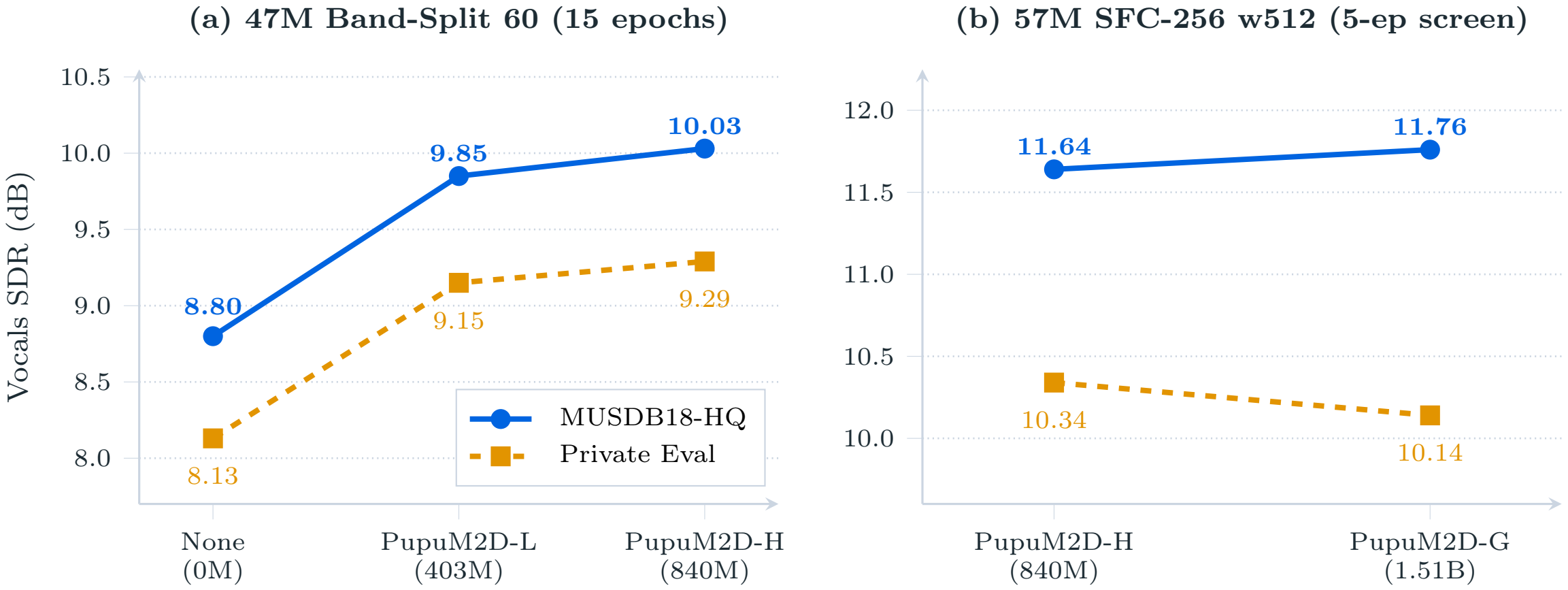
\begin{figure}[htbp]
    \centering
    \begin{tikzpicture}
\begin{groupplot}[
  sf/axis,width=0.47\linewidth,height=0.35\linewidth,
  group style={group size=2 by 1,horizontal sep=14mm}
]
\nextgroupplot[
  title={(a) 47M Band-Split 60 (15 epochs)},
  ytick={8.0,8.5,9.0,9.5,10.0,10.5},
  yticklabels={8.0,8.5,9.0,9.5,10.0,10.5},
  ylabel={Vocals SDR (dB)},
  ymin=7.7,ymax=10.55,xmin=-0.3,xmax=2.3,
  xtick={0,1,2},
  xticklabels={{None\\(0M)},{PupuM2D-L\\(403M)},{PupuM2D-H\\(840M)}},
  legend style={at={(0.98,0.04)},anchor=south east},
]
\addplot+[
  sf/blue line,line width=1.5pt,
  mark=*,mark size=2pt,
  mark options={solid,draw=none,fill=SFBlue},
  sf/values,
  every node near coord/.append style={
    anchor=south,text=SFBlue,font=\scriptsize\bfseries\boldmath,
    yshift={\ifnum\coordindex=0 2pt\else 0pt\fi},
  },
] coordinates {(0,8.80) (1,9.85) (2,10.03)};
\addlegendentry{MUSDB18-HQ}

\addplot+[
  sf/amber line,line width=1.5pt,
  mark=square*,mark size=2pt,
  mark options={solid,draw=none,fill=SFAmber},
  sf/values,
  every node near coord/.append style={
    anchor=north,yshift=-4pt,text=SFAmber,
  },
] coordinates {(0,8.13) (1,9.15) (2,9.29)};
\addlegendentry{Private Eval}

\nextgroupplot[
  title={(b) 57M SFC-256 w512 (5-ep screen)},
  ytick={10.0,10.5,11.0,11.5,12.0},
  yticklabels={10.0,10.5,11.0,11.5,12.0},
  ymin=9.6,ymax=12.25,xmin=-0.35,xmax=1.35,
  xtick={0,1},
  xticklabels={{PupuM2D-H\\(840M)},{PupuM2D-G\\(1.51B)}},
]
\addplot+[
  sf/blue line,line width=1.5pt,
  mark=*,mark size=2pt,
  mark options={solid,draw=none,fill=SFBlue},
  sf/values,
  every node near coord/.append style={
    anchor=south,text=SFBlue,font=\scriptsize\bfseries\boldmath,
  },
] coordinates {(0,11.64) (1,11.76)};

\addplot+[
  sf/amber line,line width=1.5pt,
  mark=square*,mark size=2pt,
  mark options={solid,draw=none,fill=SFAmber},
  sf/values,
  every node near coord/.append style={
    anchor=north,yshift=-4pt,text=SFAmber,
  },
] coordinates {(0,10.34) (1,10.14)};

\end{groupplot}
\end{tikzpicture}
    \caption{Conditioning encoder scale within the PupuM2D family (uSDR). (a) On the 47M baseline (15 epochs), scaling Large (403M) $\to$ Huge (840M) adds $+0.18$ / $+0.14$~dB. (b) On the 57M SFC-256 w512 separator (5-epoch screen), scaling Huge $\to$ Giant (1.51B) saturates on MUSDB18-HQ and regresses on Private Eval ($-0.20$~dB).}
    \label{fig:abl_enc_scale}
\end{figure}

\Cref{fig:abl_backbone} and \cref{tab:abl_backbone} report the full 15-epoch conditioning backbone ablation. \cref{fig:abl_enc_scale} and \cref{tab:abl_enc_scale} isolate conditioning encoder scale within the PupuM2D family (Large 403M vs.\ Huge 840M vs.\ Giant 1.51B, measured for the context encoder we run, including its patch embedding; its SwiGLU MLPs make these counts larger than the nominal ViT sizes of 307M/632M in \citet{pupum2d2026} and 1.1B on its model card), interaction with separator capacity (47M Band-Split 60 vs.\ 57.4M SFC-256 w512), and test-time causality interventions (correct vs.\ wrong-song donor vs.\ bypassed conditioning).

\begin{table}[htbp]
    \centering
    \footnotesize
    \setlength{\tabcolsep}{4pt}
    \begin{NiceTabular}{l r c c c c r}
    \CodeBefore
    \rectanglecolor{metabg}{9-1}{9-7}
    \Body
    \toprule
    \textbf{Conditioning Encoder} & \textbf{Params} & \textbf{MUSDB} & \textbf{MUSDB $\Delta$uSDR [95\% CI]} & \textbf{Priv.\ Eval} & \textbf{Priv.\ Eval $\Delta$uSDR [95\% CI]} & \textbf{GPU-h} \\
    \midrule
    None (Control 8~s) & 0 & 8.80 & --- & 8.13 & --- & 51 \\
    ACE-Step 1.5 VAE & 84M & 9.15 & $+0.36\;[+0.28, +0.44]$ & 8.42 & $+0.29\;[+0.16, +0.43]$ & 53 \\
    MOSS-Music & 644M & 9.39 & $+0.59\;[+0.48, +0.70]$ & 8.39 & $+0.26\;[+0.08, +0.43]$ & 54 \\
    MusicFM & 330M & 9.48 & $+0.68\;[+0.53, +0.88]$ & 8.48 & $+0.35\;[+0.20, +0.50]$ & 51 \\
    MusicFM + MOSS & 974M & 9.58 & $+0.78\;[+0.62, +1.00]$ & 8.43 & $+0.30\;[+0.11, +0.49]$ & 56 \\
    MusicFM + MOSS + VAE & 1.06B & 9.54 & $+0.74\;[+0.58, +0.94]$ & 8.53 & $+0.40\;[+0.21, +0.59]$ & 62 \\
    PupuM2D-Large & 403M & 9.85 & $+1.06\;[+0.82, +1.31]$ & 9.15 & $+1.02\;[+0.86, +1.19]$ & 58 \\
    \textbf{PupuM2D-Huge} & \textbf{840M} & \textbf{10.03} & $\mathbf{+1.23\;[+1.06, +1.45]}$ & \textbf{9.29} & $\mathbf{+1.16\;[+0.97, +1.36]}$ & \textbf{61} \\
    \bottomrule
    \end{NiceTabular}
    \caption{Vocal separation ablation of pre-trained conditioning backbones on a fixed 46.7M 60-band Mel-Band RoFormer (8~s crops, 15 epochs).}
    \label{tab:abl_backbone}
\end{table}

\begin{table}[htbp]
    \centering
    \footnotesize
    \setlength{\tabcolsep}{2.4pt}
    \begin{NiceTabular}{l l c c c c}
    \toprule
    \textbf{Study} & \textbf{Setting} & \textbf{Enc.} & \textbf{MUSDB} & \textbf{Priv.\ Eval} & \textbf{Paired $\Delta$uSDR (MUSDB / Priv.\ Eval)} \\
    \midrule
    \multirow{2}{*}{Scale (47M)} & PupuM2D-Large & 403M & 9.85 & 9.15 & --- \\
    & PupuM2D-Huge & 840M & \textbf{10.03} & \textbf{9.29} & $+0.18\;[+0.07, +0.33]$ / $+0.14\;[+0.02, +0.28]$ \\
    \midrule
    \multirow{2}{*}{Scale (57M)} & PupuM2D-Huge & 840M & 11.64 & \textbf{10.34} & --- \\
    & PupuM2D-Giant & 1.51B & 11.76 & 10.14 & $+0.12\;[-0.05, +0.30]$ / $-0.20\;[-0.37, -0.03]$ \\
    \midrule
    \multirow{2}{*}{Capacity} & 47M BS-60 (+H) & 840M & $8.80 \to 10.03$ & $8.13 \to 9.29$ & $+1.23\;[+1.06, +1.45]$ / $+1.16\;[+0.97, +1.36]$ \\
    & 57M SFC (+H) & 840M & $12.14 \to 12.88$ & $11.23 \to 11.61$ & $+0.73\;[+0.28, +1.55]^\dagger$ / $+0.37\;[+0.20, +0.57]$ \\
    \midrule
    \multirow{3}{*}{Causality} & Correct (MusicFM 30~s) & 330M & --- & \textbf{8.47} & --- \\
    & Wrong-song donor & 330M & --- & 0.95 & $-7.52$~dB \\
    & Bypassed (zeroed) & 330M & --- & $-0.02$ & $-8.49$~dB \\
    \bottomrule
    \end{NiceTabular}
    \caption{Conditioning encoder scale, interaction with separator capacity, and test-time causality intervention. $^\dagger$Excluding one volatile MUSDB18-HQ track (\emph{PR -- Happy Daze}, $+19.3$~dB), the paired gain on the remaining 49 tracks is $+0.36\;[+0.26, +0.46]$~dB, closely matching the $+0.37$~dB Private Eval gain (improving 47/50 and 90/105 songs).}
    \label{tab:abl_enc_scale}
\end{table}

\begin{table}[htbp]
    \centering
    \footnotesize
    \setlength{\tabcolsep}{3pt}
    \begin{NiceTabular}{l c c c c}
    \toprule
    \textbf{Run / Paired Comparison (47M BS-60, 15~ep)} & \textbf{MUSDB} & \textbf{Priv.\ Eval} & \textbf{MUSDB $\Delta$uSDR [95\% CI]} & \textbf{Priv.\ Eval $\Delta$uSDR [95\% CI]} \\
    \midrule
    Control, no encoder (seed 42) & 8.80 & 8.13 & --- & --- \\
    PupuM2D-Huge random init, frozen (seed 43) & 9.00 & 8.25 & $+0.20\;[+0.13, +0.28]$ vs.\ ctrl & $+0.12\;[+0.00, +0.24]$ vs.\ ctrl \\
    PupuM2D-Huge pre-trained (seed 42) & 10.03 & 9.29 & $+1.23\;[+1.06, +1.45]$ vs.\ ctrl & $+1.16\;[+0.97, +1.36]$ vs.\ ctrl \\
    PupuM2D-Huge pre-trained (seed 43) & 9.96 & 9.22 & $+1.16\;[+0.98, +1.37]$ vs.\ ctrl & $+1.10\;[+0.92, +1.28]$ vs.\ ctrl \\
    PupuM2D-Huge pre-trained (seed 44) & 9.99 & 9.27 & $+1.19\;[+1.02, +1.40]$ vs.\ ctrl & $+1.15\;[+0.96, +1.35]$ vs.\ ctrl \\
    \midrule
    \textbf{Pre-trained $-$ Random init (seed 43)} & --- & --- & $\mathbf{+0.96\;[+0.80, +1.17]}$ & $\mathbf{+0.98\;[+0.83, +1.14]}$ \\
    3-seed mean gain vs.\ control (SD) & --- & --- & $+1.20$ (SD $0.04$) & $+1.14$ (SD $0.03$) \\
    Pairwise seed noise (range across 42/43/44) & --- & --- & $-0.07$ to $+0.03$ & $-0.06$ to $+0.05$ \\
    \bottomrule
    \end{NiceTabular}
    \caption{Random-initialization frozen encoder control and 3-seed reproducibility on the 46.7M width-256 vocal separation baseline (15 epochs, uSDR). Pre-training accounts for $+0.96$ / $+0.98$~dB over the matched-seed random-init encoder with identical 6.8M adapters. Seeds 43/44 and random-init trained with \texttt{torch.compile} (rounding only); all five checkpoints were re-scored with one evaluator reproducing the original numbers. Because the control is a single seed (2 GPUs vs.\ 4 GPUs for conditioned runs), pre-trained minus random-init at seed 43 is the strictly matched comparison.}
    \label{tab:abl_random_seeds}
\end{table}

\FloatBarrier
\section{Spectral Front-End, Band Count, Geometry, and Alternative Architectures}
\label{app:arch}

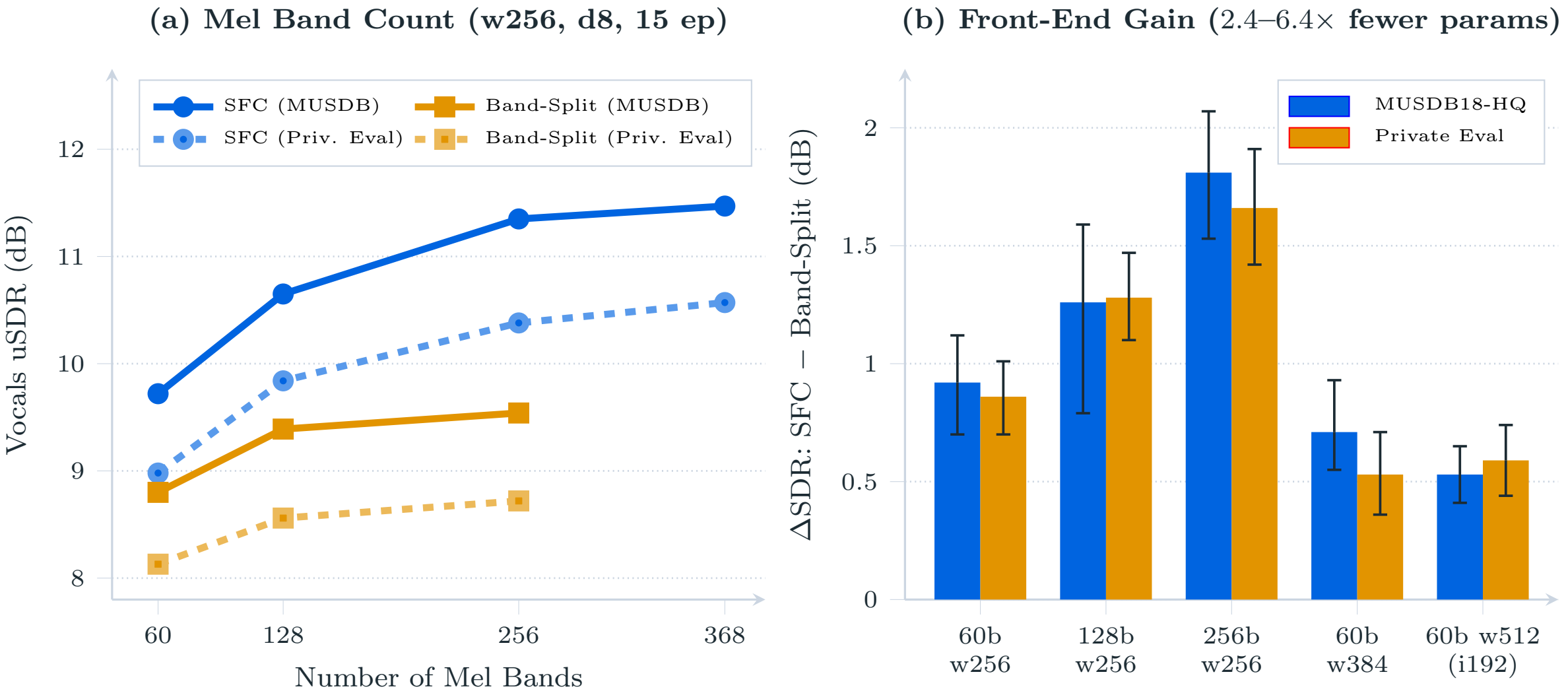
\begin{figure}[htbp]
    \centering
\begingroup
\pgfplotsset{sf/errors/.append style={
  error bars/error mark options={
    rotate=90,draw=SFDark,mark size=2pt,line width=0.7pt,
  },
}}
\begin{tikzpicture}
\begin{groupplot}[
  sf/axis,width=0.49\linewidth,height=69mm,
  group style={group size=2 by 1,horizontal sep=14mm}
]
\nextgroupplot[
  title={(a) Mel Band Count (w256, d8, 15 ep)},
  xlabel={Number of Mel Bands},ylabel={Vocals uSDR (dB)},
  ymin=7.8,ymax=12.75,xmin=35,xmax=390,xtick={60,128,256,368},
  legend columns=2,transpose legend,
  legend style={at={(0.98,0.98)},anchor=north east,font=\tiny,column sep=0pt},
]
\addplot+[sf/blue line,line width=2pt,mark=*,
  mark options={solid,draw=none,fill=SFBlue}]
coordinates {(60,9.72) (128,10.65) (256,11.35) (368,11.47)};
\addlegendentry{SFC (MUSDB)}

\addplot+[sf/blue line,dashed,color=SFBlue!65,line width=2pt,mark=*,
  mark options={solid,draw=none,fill=SFBlue}]
coordinates {(60,8.98) (128,9.84) (256,10.38) (368,10.57)};
\addlegendentry{SFC (Priv. Eval)}

\addplot+[color=SFAmber,mark=square*,line width=2pt,
  mark options={solid,draw=none,fill=SFAmber}]
coordinates {(60,8.80) (128,9.39) (256,9.54)};
\addlegendentry{Band-Split (MUSDB)}

\addplot+[sf/amber line,color=SFAmber!65,line width=2pt,mark=square*,
  mark options={solid,draw=none,fill=SFAmber}]
coordinates {(60,8.13) (128,8.56) (256,8.72)};
\addlegendentry{Band-Split (Priv. Eval)}

\nextgroupplot[
  ybar,title={(b) Front-End Gain ($2.4$--$6.4\times$ fewer params)},
  ylabel={$\Delta$SDR: SFC $-$ Band-Split (dB)},
  ymin=0,ymax=2.25,xmin=-0.6,xmax=4.6,
  xtick={0,1,2,3,4},
  xticklabels={{60b\\w256},{128b\\w256},{256b\\w256},
    {60b\\w384},{60b w512\\(i192)}},
  legend style={at={(0.98,0.98)},anchor=north east,font=\tiny},
]
\addplot+[sf/bar,fill=SFBlue,bar width=4.6mm,bar shift=-2.3mm,sf/errors]
table[x=x,y=y,y error minus expr=\thisrow{y}-\thisrow{lo},
  y error plus expr=\thisrow{hi}-\thisrow{y}] {
x y lo hi
0 0.92 0.70 1.12
1 1.26 0.79 1.59
2 1.81 1.53 2.07
3 0.71 0.55 0.93
4 0.53 0.41 0.65
};
\addlegendentry{MUSDB18-HQ}
\addplot+[sf/bar,fill=SFAmber,bar width=4.6mm,bar shift=2.3mm,sf/errors]
table[x=x,y=y,y error minus expr=\thisrow{y}-\thisrow{lo},
  y error plus expr=\thisrow{hi}-\thisrow{y}] {
x y lo hi
0 0.86 0.70 1.01
1 1.28 1.10 1.47
2 1.66 1.42 1.91
3 0.53 0.36 0.71
4 0.59 0.44 0.74
};
\addlegendentry{Private Eval}
\end{groupplot}
\end{tikzpicture}
\endgroup
    \caption{(a) Mel band count scaling at fixed width 256, depth 8 (15 epochs, uSDR): Band-Split saturates after 128 bands while SFC scales cleanly to 256 bands. (b) SFC minus Band-Split at matched configurations ($2.4$--$6.4\times$ fewer parameters).}
    \label{fig:abl_bands_fe}
\end{figure}

\begin{figure}[htbp]
    \centering
\begin{tikzpicture}
\begin{groupplot}[
  sf/axis,width=0.35\linewidth,height=0.35\linewidth,
  group style={group size=3 by 1,horizontal sep=12mm},
  tick label style={font=\scriptsize},label style={font=\small},
  title style={font=\small\bfseries,align=center},
]
\nextgroupplot[
  title={(a) Transformer Width},ylabel={Vocals SDR (dB)},
  xlabel={Transformer Width (SFC inner)},
  ymin=9.9,ymax=12.65,xmin=220,xmax=548,
  xtick={256,384,512},xticklabels={{256\\(i96)},{384\\(i144)},{512\\(i192)}},
  ytick={10,10.5,...,12.5},
  yticklabel style={/pgf/number format/fixed,/pgf/number format/precision=1,/pgf/number format/fixed zerofill},
  legend style={at={(0.98,0.04)},anchor=south east,font=\scriptsize},
]
\addplot+[sf/blue line,mark=*,line width=1.5pt,
  mark options={solid,draw=none,fill=SFBlue},sf/values,
  every node near coord/.append style={font=\scriptsize\bfseries,anchor=south,text=SFBlue}]
coordinates {(256,11.35) (384,11.94) (512,12.14)};
\addlegendentry{MUSDB}
\addplot+[sf/amber line,mark=square*,,line width=1.5pt,
  mark options={solid,draw=none,fill=SFAmber},sf/values,
  every node near coord/.append style={font=\scriptsize,anchor=north,yshift=-4pt,text=SFAmber}]
coordinates {(256,10.38) (384,10.95) (512,11.23)};
\addlegendentry{Priv. Eval}

\nextgroupplot[
  title={(b) Transformer Depth},xlabel={Transformer Depth},
  ymin=9.9,ymax=12.95,xmin=7,xmax=13,
  xtick={8,12},xticklabels={8 layers,12 layers},
  legend columns=2,
  legend style={at={(0.5,0.99)},anchor=north,font=\tiny,column sep=1pt},
]
\addplot+[sf/blue line,mark=*,line width=1.5pt,
  mark options={solid,draw=none,fill=SFBlue}]
coordinates {(8,11.35) (12,11.63)};
\addlegendentry{w256 MUSDB}
\addplot+[sf/blue line,dashed,opacity=0.65,line width=1.5pt,mark=*,
  mark options={solid,draw=none,fill=SFBlue}]
coordinates {(8,10.38) (12,10.60)};
\addlegendentry{w256 Priv. Eval}
\addplot+[color=SFTeal,mark=square*,line width=1.5pt,
  mark options={solid,draw=none,fill=SFTeal}]
coordinates {(8,11.94) (12,12.06)};
\addlegendentry{w384 MUSDB}
\addplot+[color=SFTeal,mark=square*,dashed,opacity=0.65,line width=1.5pt,
  mark options={solid,draw=none,fill=SFTeal}]
coordinates {(8,10.95) (12,11.15)};
\addlegendentry{w384 Priv. Eval}

\nextgroupplot[
  ybar,title={(c) SFC Internal Width},ylabel={$\Delta$SDR (dB)},
  ymin=-0.18,ymax=0.45,xmin=-0.6,xmax=1.6,
  xtick={0,1},
  xticklabels={{$96\rightarrow192$\\(60b, 15ep)},{$192\rightarrow384$\\(256b, 5ep)}},
]
\addplot+[sf/bar,fill=SFBlue,bar width=7mm,bar shift=-3.5mm,sf/signed values,
  every node near coord/.append style={font=\scriptsize\bfseries,text=SFBlue}]
coordinates {(0,0.27) (1,0.15)};
\addplot+[sf/bar,fill=SFAmber,bar width=7mm,bar shift=3.5mm,sf/signed values,
  every node near coord/.append style={font=\scriptsize,text=SFAmber}]
coordinates {(0,0.33) (1,-0.06)};
\draw[SFDark,line width=0.6pt] (axis cs:-0.6,0) -- (axis cs:1.6,0);
\end{groupplot}
\end{tikzpicture}
    \caption{Backbone geometry ablations separated by variable (uSDR): (a) transformer width with proportional SFC internal width (256 bands, depth 8, 15 epochs); (b) transformer depth at fixed width 256 and width 384 (256 bands, 15 epochs); (c) SFC internal width holding the transformer backbone constant.}
    \label{fig:abl_geom}
\end{figure}
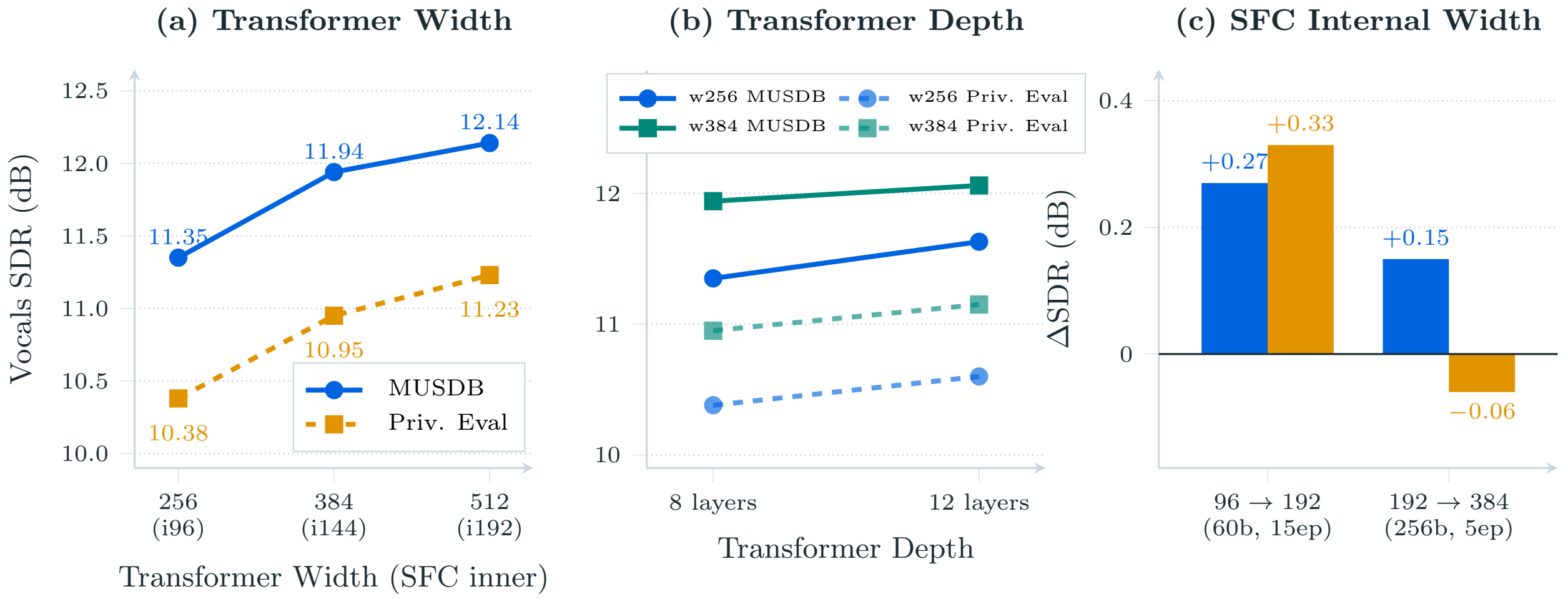

\Cref{fig:abl_bands_fe} and \cref{tab:abl_frontend,tab:abl_bands} present the spectral front-end and mel band count ablations. \cref{fig:abl_geom} and \cref{tab:abl_geom} separate transformer width, transformer depth, and SFC internal width. Note that bands and width stack additively under SFC: raising bands alone ($60 \to 128$, $+0.93$ / $+0.86$~dB) and width alone ($256 \to 384$, $+0.50$ / $+0.49$~dB) sum to $+1.43$ / $+1.35$~dB, matching SFC 128 w384 ($+1.51$ / $+1.38$~dB). \cref{tab:abl_alt_arch} summarizes five alternative sequence backbones and output-head screens.

\begin{table}[htbp]
    \centering
    \footnotesize
    \setlength{\tabcolsep}{4pt}
    \begin{NiceTabular}{l c c c c}
    \toprule
    \textbf{Matched Configuration} & \textbf{Params (BS $\to$ SFC)} & \textbf{MUSDB} & \textbf{MUSDB $\Delta$uSDR [95\% CI]} & \textbf{Priv.\ Eval $\Delta$uSDR [95\% CI]} \\
    \midrule
    60 bands, w256 d8 & 46.7M $\to$ 13.9M ($3.4\times$) & $8.80 \to 9.72$ & $+0.92\;[+0.70, +1.12]$ & $+0.86\;[+0.70, +1.01]$ \\
    128 bands, w256 d8 & 65.0M $\to$ 14.4M ($4.5\times$) & $9.39 \to 10.65$ & $+1.26\;[+0.79, +1.59]$ & $+1.28\;[+1.10, +1.47]$ \\
    256 bands, w256 d8 & 98.9M $\to$ 15.5M ($6.4\times$) & $9.54 \to 11.35$ & $+1.81\;[+1.53, +2.07]$ & $+1.66\;[+1.42, +1.91]$ \\
    60 bands, w384 d8 & 91.3M $\to$ 29.9M ($3.1\times$) & $9.51 \to 10.22$ & $+0.71\;[+0.55, +0.93]$ & $+0.53\;[+0.36, +0.71]$ \\
    60 bands, w512 d10 (i96) & 162.7M $\to$ 64.8M ($2.5\times$) & $10.11 \to 10.38$ & $+0.26\;[+0.04, +0.43]$ & $+0.25\;[+0.05, +0.44]$ \\
    60 bands, w512 d10 (i192) & 162.7M $\to$ 66.8M ($2.4\times$) & $10.11 \to 10.64$ & $+0.53\;[+0.41, +0.65]$ & $+0.59\;[+0.44, +0.74]$ \\
    \bottomrule
    \end{NiceTabular}
    \caption{Spectral front-end vocal separation ablation: SFC minus Band-Split at matched band counts and transformer shapes (15 epochs, unconditioned).}
    \label{tab:abl_frontend}
\end{table}

\begin{table}[htbp]
    \centering
    \footnotesize
    \setlength{\tabcolsep}{4pt}
    \begin{NiceTabular}{l c r r c c}
    \toprule
    \textbf{Front-End} & \textbf{Band Step} & \textbf{$\Delta$Params} & \textbf{GPU-h} & \textbf{MUSDB $\Delta$uSDR [95\% CI]} & \textbf{Priv.\ Eval $\Delta$uSDR [95\% CI]} \\
    \midrule
    Band-Split (w256 d8) & $60 \to 128$ & $+18.3$M & $51 \to 85$ & $+0.59\;[+0.48, +0.71]$ & $+0.43\;[+0.31, +0.54]$ \\
    Band-Split (w256 d8) & $128 \to 256$ & $+33.9$M & $85 \to 208$ & $+0.15\;[+0.02, +0.26]$ & $+0.17\;[+0.06, +0.27]$ \\
    \midrule
    SFC (w256 d8, i96) & $60 \to 128$ & $+0.6$M & $52 \to 86$ & $+0.93\;[+0.66, +1.14]$ & $+0.86\;[+0.69, +1.04]$ \\
    SFC (w256 d8, i96) & $128 \to 256$ & $+1.1$M & $86 \to 154$ & $+0.70\;[+0.56, +0.89]$ & $+0.54\;[+0.36, +0.75]$ \\
    SFC (w256 d8, i96) & $256 \to 368$ & $+0.9$M & $154 \to 261$ & $+0.12\;[-0.04, +0.23]$ & $+0.19\;[+0.01, +0.36]$ \\
    \bottomrule
    \end{NiceTabular}
    \caption{Mel band count scaling for vocal separation at fixed transformer width 256 and depth 8 (15 epochs, unconditioned).}
    \label{tab:abl_bands}
\end{table}

\begin{table}[htbp]
    \centering
    \footnotesize
    \setlength{\tabcolsep}{3pt}
    \begin{NiceTabular}{l l c c c c}
    \toprule
    \textbf{Axis} & \textbf{Comparison (Fixed Variables)} & \textbf{Params} & \textbf{MUSDB} & \textbf{MUSDB $\Delta$uSDR [95\% CI]} & \textbf{Priv.\ Eval $\Delta$uSDR [95\% CI]} \\
    \midrule
    \multirow{4}{*}{Width} & w256 $\to$ w384 (60b BS, d8) & $46.7 \to 91.3$M & $8.80 \to 9.51$ & $+0.71\;[+0.34, +0.96]$ & $+0.82\;[+0.69, +0.95]$ \\
    & w256 $\to$ w384 (60b SFC i96) & $13.9 \to 29.9$M & $9.72 \to 10.22$ & $+0.50\;[+0.40, +0.61]$ & $+0.49\;[+0.36, +0.64]$ \\
    & w256/i96 $\to$ w384/i144 (256b) & $15.5 \to 33.2$M & $11.35 \to 11.94$ & $+0.59\;[+0.48, +0.73]$ & $+0.57\;[+0.43, +0.70]$ \\
    & w384/i144 $\to$ w512/i192 (256b) & $33.2 \to 57.4$M & $11.94 \to 12.14$ & $+0.20\;[-0.24, +0.47]^\ddagger$ & $+0.28\;[+0.14, +0.43]$ \\
    \midrule
    \multirow{2}{*}{Depth} & d8 $\to$ d12 (256b, w256 i96) & $15.5 \to 21.8$M & $11.35 \to 11.63$ & $+0.29\;[+0.16, +0.48]$ & $+0.21\;[+0.05, +0.37]$ \\
    & d8 $\to$ d12 (256b, w384 i144) & $33.2 \to 47.4$M & $11.94 \to 12.06$ & $+0.11\;[-0.10, +0.26]$ & $+0.20\;[+0.09, +0.32]$ \\
    \midrule
    \multirow{2}{*}{SFC} & i96 $\to$ i192 (60b w512 d10) & $64.8 \to 66.8$M & $10.38 \to 10.64$ & $+0.27\;[+0.12, +0.50]$ & $+0.33\;[+0.19, +0.50]$ \\
    & i192 $\to$ i384 (256b, 5~ep) & 65.5M base & $11.64 \to 11.79$ & $+0.15\;[+0.01, +0.30]$ & $-0.06\;[-0.22, +0.09]$ \\
    \bottomrule
    \end{NiceTabular}
    \caption{Backbone geometry vocal separation ablations separated by transformer width, transformer depth, and SFC internal width. $^\ddagger$Without \emph{PR -- Happy Daze}, w512 exceeds w384 by $+0.39\;[+0.29, +0.50]$~dB on MUSDB18-HQ.}
    \label{tab:abl_geom}
\end{table}

\begin{table}[htbp]
    \centering
    \footnotesize
    \setlength{\tabcolsep}{3.5pt}
    \begin{NiceTabular}{l l c c c}
    \toprule
    \textbf{Architecture Variant} & \textbf{Baseline} & \textbf{MUSDB $\Delta$uSDR} & \textbf{Priv.\ Eval $\Delta$uSDR} & \textbf{Cost} \\
    \midrule
    Mag./Phase SFC~\citep{deng2026mpascnet} & Complex SFC (e5) & $+0.05\;[-0.07, +0.17]$ & $-0.10\;[-0.26, +0.06]$ & $1.06\times$ \\
    Stereo $2\times 2$ side-ref.\ head & Mask + EMA (e5) & $-0.04\;[-0.16, +0.09]$ & $+0.02\;[-0.06, +0.12]$ & $1.00\times$ \\
    BS-Locoformer (w256) & RoFormer (e5) & $-0.43$ & $-0.54$ & $1.19\times$ \\
    SCNet (59M, uncond.) & Uncond.\ w512 & \multicolumn{2}{c}{Val.\ $-2.70$~dB (9.00 vs.\ 11.70)} & --- \\
    BSMamba2~\citep{kim2025bsmamba2} & Combined (e1) & \multicolumn{2}{c}{Val.\ $-5.14$~dB at e1 (stopped)} & $\sim 2.0\times$ \\
    \bottomrule
    \end{NiceTabular}
    \caption{Alternative backbone and output-head vocal separation screens (5-epoch protocol on SFC-256 w512 + PupuM2D-Huge, except SCNet which is unconditioned).}
    \label{tab:abl_alt_arch}
\end{table}

\FloatBarrier
\section{Temporal Context, Crop Length, and Whole-Song Memory}
\label{app:context}

\begin{figure}[htbp]
    \centering
    \begin{tikzpicture}
\begin{groupplot}[sf/axis,width=0.49\linewidth,height=0.4\linewidth,
  group style={group size=2 by 1,horizontal sep=20mm}]
\nextgroupplot[
  ybar,title={(a) Longer Crops \& Context (47M, 15 ep)},ylabel={$\Delta$SDR (dB)},
  ymin=-0.30,ymax=0.25,xmin=-0.6,xmax=3.6,
  xtick={0,1,2,3},xticklabels={{Control\\(30s vs 8s)},{MusicFM\\(30s ctx vs 8s)},
    {MusicFM\\(30s vs 8s)},{MOSS\\(30s vs 8s)}},
ytick={-0.3,-0.2,...,0.2},
yticklabel style={/pgf/number format/fixed,/pgf/number format/precision=1,/pgf/number format/fixed zerofill},
  legend style={at={(0.98,0.04)},anchor=south east,font=\scriptsize},
]
\addplot+[sf/bar,fill=SFBlue,bar width=5mm,bar shift=-2.5mm] table[x=x,y=y] {
x y
0 -0.01
1 0.09
2 -0.06
3 -0.04
};
\addlegendentry{MUSDB18-HQ}
\addplot+[sf/bar,fill=SFAmber,bar width=5mm,bar shift=2.5mm] table[x=x,y=y] {
x y
0 -0.19
1 -0.01
2 0.07
3 -0.08
};
\addlegendentry{Private Eval}
\draw[SFDark,line width=0.6pt] (axis cs:-0.6,0) -- (axis cs:3.6,0);
\nextgroupplot[
  ybar,title={(b) Whole-Song Context (5-ep screen)},
  ylabel={$\Delta$SDR vs. 8 s Crop Baseline (dB)},
  ymin=-0.05,ymax=0.27,xmin=-0.5,xmax=1.5,
  xtick={0,1},xticklabels={{Mixture\\Song Memory},{Oracle Vocals\\Song Memory}},
  ytick={-0.05,0,...,0.25},
yticklabel style={/pgf/number format/fixed,/pgf/number format/precision=2,/pgf/number format/fixed zerofill},
  legend style={at={(0.03,0.98)},anchor=north west,font=\scriptsize, fill opacity=0.7},
]
\draw[SFRed,dashed,line width=0.8pt] (axis cs:-0.5,0.20) -- (axis cs:1.5,0.20);
\addlegendimage{line legend,draw=SFRed,dashed,line width=0.8pt}
\addlegendentry{Adoption bar (+0.20 dB)}
\addplot+[sf/bar,fill=SFBlue,bar width=10mm,bar shift=-5mm,sf/signed values,
  every node near coord/.append style={font=\scriptsize\bfseries,text=SFBlue}] table[x=x,y=y] {
x y
0 0.04
1 0.13
};
\addlegendentry{MUSDB18-HQ}
\addplot+[sf/bar,fill=SFAmber,bar width=10mm,bar shift=5mm,sf/signed values,
  every node near coord/.append style={font=\scriptsize,text=SFAmber}] table[x=x,y=y] {
x y
0 0.07
1 0.09
};
\addlegendentry{Private Eval}
\draw[SFDark,line width=0.6pt] (axis cs:-0.5,0) -- (axis cs:1.5,0);
\end{groupplot}
\end{tikzpicture}
    \caption{Temporal context and crop length ablations (uSDR). (a) Extending conditioning context or training crop length from 8~s to 30~s results in negligible or negative changes. (b) Whole-song cross-attention memory adds $<0.15$~dB even with an oracle clean-vocal memory.}
    \label{fig:abl_context}
\end{figure}
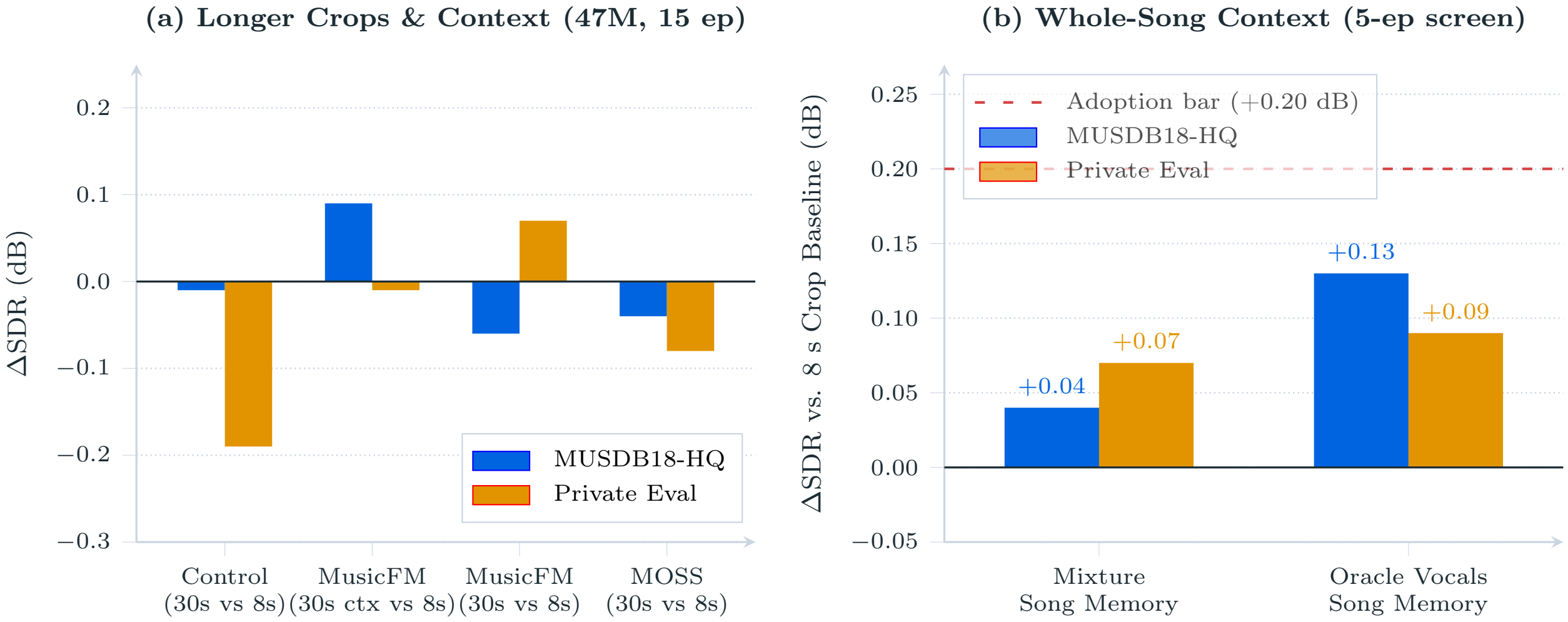

\Cref{fig:abl_context} and \cref{tab:abl_context} evaluate three independent temporal-context axes: (1)~conditioning context window (30~s vs.\ 8~s around each 8~s crop for MusicFM: $+0.09$ / $-0.01$~dB at $+31\%$ GPU-hours); (2)~training crop duration at matched audio per update (30~s vs.\ 8~s across Control, MusicFM, and MOSS: no gain; in an earlier 4-stem sweep, 3~s $\times$ 2 epochs scored 6.99~dB vs.\ 6.82~dB for 6~s $\times$ 1 epoch at matched audio exposure, while 8~s maximized I/O throughput at $156\times$ vs.\ $115\times$ real-time); and (3)~whole-song cross-attention memory (half-second log-mel tokens of the rest of the song), where even an oracle clean-vocal memory added only $+0.13$ / $+0.09$~dB, below our $+0.20$~dB adoption bar.

\begin{table}[htbp]
    \centering
    \footnotesize
    \setlength{\tabcolsep}{4.5pt}
    \begin{NiceTabular}{l l c c}
    \toprule
    \textbf{Context Axis} & \textbf{Comparison} & \textbf{MUSDB $\Delta$uSDR [95\% CI]} & \textbf{Priv.\ Eval $\Delta$uSDR [95\% CI]} \\
    \midrule
    Conditioning context & MusicFM 30~s ctx vs.\ 8~s ctx (15~ep) & $+0.09\;[+0.03, +0.17]$ & $-0.01\;[-0.16, +0.14]$ \\
    \midrule
    \multirow{3}{*}{Crop length (30~s vs.\ 8~s)} & Control 30~s vs.\ Control 8~s (15~ep) & $-0.01\;[-0.14, +0.14]$ & $-0.19\;[-0.37, -0.04]$ \\
    & MusicFM 30~s vs.\ MusicFM 8~s (15~ep) & $-0.06\;[-0.13, +0.02]$ & $+0.07\;[-0.08, +0.24]$ \\
    & MOSS 30~s vs.\ MOSS 8~s (15~ep) & $-0.04\;[-0.12, +0.03]$ & $-0.08\;[-0.22, +0.09]$ \\
    \midrule
    \multirow{2}{*}{Whole-song memory} & Mixture song memory vs.\ none (5~ep) & $+0.04\;[-0.05, +0.10]$ & $+0.07\;[-0.01, +0.16]$ \\
    & Oracle clean-vocal memory vs.\ none (5~ep) & $+0.13\;[+0.05, +0.20]$ & $+0.09\;[-0.07, +0.23]$ \\
    \bottomrule
    \end{NiceTabular}
    \caption{Temporal context, crop length, and whole-song memory vocal separation ablations.}
    \label{tab:abl_context}
\end{table}

\FloatBarrier
\section{Training Recipe, Loss Function, and Data Strategy Details}
\label{app:recipe_data}

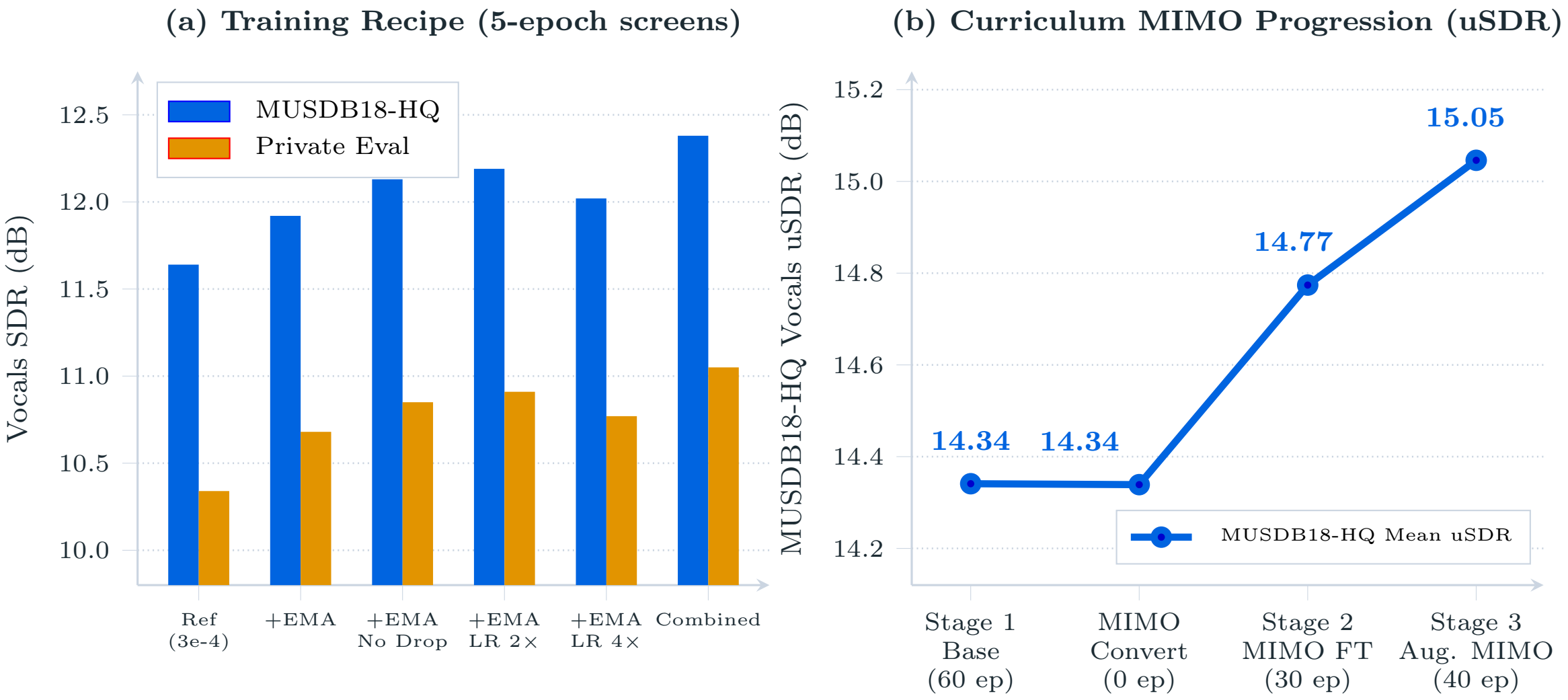
\begin{figure}[htbp]
    \centering
    \begin{tikzpicture}
\begin{groupplot}[sf/axis,width=0.47\linewidth,height=0.4\linewidth,
  group style={group size=2 by 1,horizontal sep=14mm}]
\nextgroupplot[
  ybar,title={(a) Training Recipe (5-epoch screens)},ylabel={Vocals SDR (dB)},
  ymin=9.8,ymax=12.75,xmin=-0.6,xmax=5.6,
  xtick={0,1,2,3,4,5},xticklabels={{Ref\\(3e-4)},{$+$EMA},{$+$EMA\\No Drop},
    {$+$EMA\\LR $2\times$},{$+$EMA\\LR $4\times$},Combined},
  xticklabel style={font=\tiny,align=center},
  legend style={at={(0.03,0.98)},anchor=north west,font=\scriptsize},
  yticklabel style={/pgf/number format/fixed,
                  /pgf/number format/precision=1,
                  /pgf/number format/fixed zerofill},
]
\addplot+[sf/bar,fill=SFBlue,bar width=3mm,bar shift=-1.5mm] table[x=x,y=y] {
x y
0 11.64
1 11.92
2 12.13
3 12.19
4 12.02
5 12.38
};
\addlegendentry{MUSDB18-HQ}
\addplot+[sf/bar,fill=SFAmber,bar width=3mm,bar shift=1.5mm] table[x=x,y=y] {
x y
0 10.34
1 10.68
2 10.85
3 10.91
4 10.77
5 11.05
};
\addlegendentry{Private Eval}
\nextgroupplot[
  title={(b) Curriculum MIMO Progression (uSDR)},
  ylabel={MUSDB18-HQ Vocals uSDR (dB)},
  ymin=14.12,ymax=15.24,xmin=-0.35,xmax=3.40,
  xtick={0,1,2,3},xticklabels={{Stage 1\\Base\\(60 ep)},{MIMO\\Convert\\(0 ep)},
    {Stage 2\\MIMO FT\\(30 ep)},{Stage 3\\Aug. MIMO\\(40 ep)}},
  legend style={at={(0.98,0.04)},anchor=south east,font=\tiny},
  yticklabel style={/pgf/number format/fixed,
                  /pgf/number format/precision=1,
                  /pgf/number format/fixed zerofill},
]
\addplot+[sf/blue line,line width=2pt] table[x=x,y=y] {
x y
0 14.341
1 14.339
2 14.774
3 15.046
};
\addlegendentry{MUSDB18-HQ Mean uSDR}
\node[font=\footnotesize\bfseries,text=SFBlue,anchor=south,yshift=6pt] at (axis cs:0,14.341) {14.34};
\node[font=\footnotesize\bfseries,text=SFBlue,anchor=south east,yshift=6pt,xshift=-2pt] at (axis cs:1,14.339) {14.34};
\node[font=\footnotesize\bfseries,text=SFBlue,anchor=south,yshift=6pt,xshift=-4pt] at (axis cs:2,14.774) {14.77};
\node[font=\footnotesize\bfseries,text=SFBlue,anchor=south,yshift=6pt,xshift=-3pt] at (axis cs:3,15.046) {15.05};
\end{groupplot}
\end{tikzpicture}
    \caption{(a) Single-variable training recipe ablations (5-epoch screens, uSDR): EMA, removing dropout, and doubling peak LR stack additively while $4\times$ LR overshoots. (b) Three-stage curriculum MIMO progression on MUSDB18-HQ vocals (mean uSDR; Stage 3 corresponds to 15.30~dB cSDR in \cref{tab:main_results}).}
    \label{fig:abl_recipe_ref}
\end{figure}

\Cref{fig:abl_recipe_ref} and \cref{tab:abl_recipe} give the paired bootstrap numbers for the 5-epoch vocal training recipe and loss screens alongside the three-stage curriculum MIMO progression on vocals. \cref{tab:abl_data} details all data curation, visitation-rate, self-training~\citep{xie2020noisystudent,luo2023bsrnn}, and augmentation experiments in the data-rich regime.

\begin{table}[htbp]
    \centering
    \footnotesize
    \setlength{\tabcolsep}{3.5pt}
    \begin{NiceTabular}{l l c c c c}
    \CodeBefore
    \rectanglecolor{metabg}{6-1}{6-6}
    \Body
    \toprule
    \textbf{Recipe Arm (5-ep screen)} & \textbf{Ref.} & \textbf{MUSDB} & \textbf{MUSDB $\Delta$uSDR [95\% CI]} & \textbf{Priv.\ Eval $\Delta$uSDR [95\% CI]} & \textbf{Cost} \\
    \midrule
    Plain Ref (LR $3\times 10^{-4}$, drop 0.1) & --- & 11.64 & --- & --- & $1.00\times$ \\
    + EMA 0.999 & Plain & 11.92 & $+0.28\;[+0.15, +0.44]$ & $+0.35\;[+0.13, +0.57]$ & $1.00\times$ \\
    + EMA, No Dropout & EMA & 12.13 & $+0.21\;[+0.15, +0.27]$ & $+0.17\;[+0.10, +0.23]$ & $0.90\times$ \\
    + EMA, LR $2\times$ ($6\times 10^{-4}$) & EMA & 12.19 & $+0.27\;[+0.15, +0.38]$ & $+0.22\;[+0.14, +0.31]$ & $1.00\times$ \\
    \textbf{+ EMA, No Dropout, LR $2\times$} & \textbf{EMA} & \textbf{12.38} & $\mathbf{+0.45\;[+0.38, +0.53]}$ & $\mathbf{+0.37\;[+0.30, +0.44]}$ & $\mathbf{0.88\times}$ \\
    + EMA, LR $4\times$ ($1.2\times 10^{-3}$) & LR $2\times$ & 12.02 & $-0.17\;[-0.23, -0.11]$ & $-0.13\;[-0.22, -0.06]$ & $1.00\times$ \\
    L1-SNR loss~\citep{watcharasupat2024l1snr} & Plain & --- & \multicolumn{2}{c}{Validation $-0.86$~dB at e5 (e3--e5 mean $-1.18$)} & $1.00\times$ \\
    \bottomrule
    \end{NiceTabular}
    \caption{Training recipe and loss function vocal separation ablations on SFC-256 w512 + PupuM2D-Huge (5-epoch screens).}
    \label{tab:abl_recipe}
\end{table}

\begin{table}[htbp]
    \centering
    \footnotesize
    \setlength{\tabcolsep}{3.5pt}
    \begin{NiceTabular}{l l c c l}
    \toprule
    \textbf{Data / Augmentation Lever} & \textbf{Control} & \textbf{MUSDB $\Delta$uSDR [95\% CI]} & \textbf{Priv.\ Eval $\Delta$uSDR [95\% CI]} & \textbf{Decision} \\
    \midrule
    Cross-song remixing (from scratch)$^\ddagger$ & Real mixtures & Degrades SDR & Degrades SDR & Off (Stage 1--2) \\
    Label-preserving aug.\ (5~ep) & Plain ref (e5) & $+0.15\;[-0.06, +0.41]$ & $-0.06\;[-0.25, +0.12]$ & Neutral \\
    Label-preserving aug.\ (20-ep cont.) & Unaug.\ cont.\ e20 & $-0.01$ (13.94 vs.\ 13.95) & --- & Neutral \\
    Stem-aware aug.\ (Stage 3, ep 5) & Pre-aug.\ MIMO & $-0.17\;[-0.28, -0.07]$ & --- & Transient dip \\
    \textbf{Stem-aware aug.\ (Stage 3, ep 40)} & \textbf{Stage 2 MIMO} & $\mathbf{+0.27}^\dagger$ (\textbf{15.05 uSDR}) & --- & \textbf{Adopt (Stage 3)} \\
    Target-quality filter~\citep{flowgrpo2026} & Plain ref (e5) & $+0.20\;[+0.11, +0.30]$ & $+0.13\;[-0.06, +0.32]$ & Rejected* \\
    16 crops/visit ($4\times$ songs/ep) & 64 crops/visit & $-0.25\;[-0.39, -0.11]$ & $-0.07\;[-0.29, +0.17]$ & Off \\
    Unlabeled pseudo-label self-train & Sup.\ cont.\ (e60) & $-0.13\;[-0.23, -0.04]$ & $-0.16\;[-0.42, +0.05]$ & Off \\
    \bottomrule
    \end{NiceTabular}
    \caption{Data curation and augmentation vocal separation ablations in the data-rich regime. *Target-quality filtering was rejected because it permanently drops quiet/sparse vocal passages. $^\dagger$Computed from unrounded uSDR ($15.046 - 14.774 = +0.272$~dB over Stage 2; $+0.241$~dB over the 5-epoch discriminator start checkpoint at 14.805~dB). $^\ddagger$Observed in earlier development runs prior to the pinned 5-epoch screen suite, so no paired bootstrap CI was recomputed on the pinned screen.}
    \label{tab:abl_data}
\end{table}

\FloatBarrier
\section{Iterative Refinement and Curriculum MIMO Details}
\label{app:refinement}

\Cref{tab:abl_refinement} details the 5-epoch from-scratch MIMO screens (equal steps vs.\ matched compute), carried-draft and training-free blended re-run controls, and our converged three-stage curriculum progression on vocals.

\begin{table}[htbp]
    \centering
    \footnotesize
    \setlength{\tabcolsep}{3.5pt}
    \begin{NiceTabular}{l l c c c}
    \CodeBefore
    \rectanglecolor{metabg}{10-1}{11-5}
    \Body
    \toprule
    \textbf{Refinement Method} & \textbf{Control} & \textbf{MUSDB} & \textbf{MUSDB $\Delta$uSDR [95\% CI]} & \textbf{Priv.\ Eval $\Delta$uSDR [95\% CI]} \\
    \midrule
    \multicolumn{5}{l}{\textit{5-Epoch From-Scratch Screens (Plain Ref e5: 11.64 / 10.34; Combined e5: 12.38 / 11.05~dB)}} \\
    MIMO 3-pass (plain, equal steps) & Plain ref e5 & 12.19 & $+0.55\;[+0.40, +0.73]$ & $+0.26\;[+0.10, +0.43]$ \\
    MIMO 3-pass (plain, matched FLOPs) & Plain ref e7 & 12.19 & $+0.18\;[-0.07, +0.44]$ & $-0.23\;[-0.52, +0.05]$ \\
    MIMO 3-pass (combined, eq.\ steps) & Combined e5 & 12.94 & $+0.57\;[+0.42, +0.72]$ & $+0.31\;[+0.23, +0.40]$ \\
    MIMO 3-pass (combined, matched) & Combined e7 & 12.94 & $+0.27\;[+0.14, +0.42]$ & $-0.00\;[-0.12, +0.10]$ \\
    Carried-draft MIMO & Plain ref e3 & --- & \multicolumn{2}{c}{Validation $-0.36$~dB at e3 (stopped)} \\
    \midrule
    \multicolumn{5}{l}{\textit{Converged Epoch-60 Models \& Curriculum MIMO Progression (Vocals)}} \\
    Blended re-run ($w=0.75$) & Ref e60 (13.60) & 13.63 & $+0.03\;[+0.00, +0.06]$ & $+0.01\;[-0.04, +0.07]$ \\
    \textbf{Stage 2: 3-Pass MIMO FT (30~ep)} & \textbf{Stage 1 Base (14.34)} & \textbf{14.77} & $\mathbf{+0.43\;[+0.32, +0.54]}$ & --- \\
    \textbf{Stage 3: Aug.\ MIMO FT (40~ep)} & \textbf{Stage 1 Base (14.34)} & \textbf{15.05} & $\mathbf{+0.71}$ & --- \\
    \bottomrule
    \end{NiceTabular}
    \caption{Iterative refinement ablations across 5-epoch from-scratch screens and our converged three-stage curriculum MIMO progression on MUSDB18-HQ vocals (all values in whole-song mean uSDR; Stage 3 corresponds to 15.30~dB cSDR in \cref{tab:main_results}).}
    \label{tab:abl_refinement}
\end{table}

\begin{table}[htbp]
    \centering
    \footnotesize
    \setlength{\tabcolsep}{3.5pt}
    \begin{NiceTabular}{l c c c c c c}
    \CodeBefore
    \rectanglecolor{metabg}{6-1}{6-7}
    \Body
    \toprule
    \textbf{Stem} & \textbf{1 pass} & \textbf{2 passes} & \textbf{3 passes (trained)} & \textbf{4 passes*} & \textbf{1 vs.\ 3 $\Delta$ [95\% CI]} & \textbf{2 vs.\ 3 $\Delta$ [95\% CI]} \\
    \midrule
    Vocals & 14.55 & 15.12 & 15.30 & 15.36 & $-0.75\;[-1.03, -0.31]$ & $-0.18\;[-0.20, -0.02]$ \\
    Drums & 16.14 & 16.76 & 16.84 & 16.87 & $-0.70\;[-1.64, -0.34]$ & $-0.08\;[-0.23, -0.04]$ \\
    Bass & 14.41 & 15.54 & 15.68 & 15.75 & $-1.28\;[-2.80, -0.73]$ & $-0.15\;[-0.33, -0.06]$ \\
    Other (resid.) & 11.13 & 11.96 & 12.05 & 12.07 & $-0.92\;[-1.55, -0.47]$ & $-0.09\;[-0.34, -0.02]$ \\
    \textbf{Average (cSDR)} & \textbf{14.06} & \textbf{14.84} & \textbf{14.97} & \textbf{15.01} & $\mathbf{-0.91\;[-1.40, -0.64]}$ & $\mathbf{-0.12\;[-0.21, -0.06]}$ \\
    \midrule
    Average (uSDR) & 12.91 & 13.44 & 13.52 & 13.53 & $-0.61\;[-0.73, -0.49]$ & $-0.08\;[-0.12, -0.03]$ \\
    \bottomrule
    \end{NiceTabular}
    \caption{Inference pass-count ablation on our final 3-pass-trained four-stem Stem Fission models (MUSDB18-HQ test, \emph{each stem alone} cSDR and mean uSDR in dB; differences are computed before rounding). *Pass 4 was never trained and reuses the pass-3 embedding; its average cSDR gain over 3 passes ($+0.05\;[-0.01, +0.15]$~dB) is not statistically significant.}
    \label{tab:abl_mimo_passes}
\end{table}

\FloatBarrier
\section{Full Four-Stem Metrics and \texorpdfstring{{\normalfont\ttfamily museval}}{museval} Protocol Analysis}
\label{app:fourstem}

\Cref{tab:app_fourstem_full} reports full four-stem uSDR, SI-SDR~\citep{leroux2019sdr}, whole-song multi-resolution L1-SNR (an evaluation metric in dB, distinct from the L1-SNR training loss screened in \cref{app:recipe_data}), Stage 1 $\to$ Final cSDR gains (with 95\% paired bootstrap CIs over the 50 MUSDB18-HQ tracks), and BSS Eval v4 SIR/SAR/ISR under \texttt{museval} standard.

\begin{table}[htbp]
    \centering
    \footnotesize
    \setlength{\tabcolsep}{3.5pt}
    \begin{NiceTabular}{l c c c c c}
    \toprule
    \textbf{Stem} & \textbf{Stage 1 $\to$ Final cSDR (alone)} & \textbf{uSDR mean (med.)} & \textbf{SI-SDR} & \textbf{L1-SNR} & \textbf{SIR / SAR / ISR} \\
    \midrule
    Vocals & $14.35 \to \mathbf{15.30}$ ($+0.95\;[+0.41, +1.25]$) & 15.05 (15.36) & 14.80 & 7.57 & 30.86 / 14.88 / 27.26 \\
    Drums & $15.77 \to \mathbf{16.84}$ ($+1.07\;[+0.49, +1.53]$) & 15.44 (14.67) & 15.28 & 7.79 & 23.58 / 14.77 / 23.95 \\
    Bass & $13.77 \to \mathbf{15.68}$ ($+1.92\;[+1.14, +3.81]$) & 13.43 (13.76) & 13.08 & 6.13 & 26.85 / 10.90 / 15.25 \\
    Other* & $10.98 \to \mathbf{12.05}$ ($+1.07\;[+0.60, +1.84]$) & 10.15 (10.81) & 9.55 & 6.58 & 15.41 / 8.93 / 21.84 \\
    \midrule
    \textbf{Average} & $13.72 \to \mathbf{14.97}$ ($\mathbf{+1.25}$) & \textbf{13.52} (13.65) & \textbf{13.18} & \textbf{7.02} & --- \\
    \bottomrule
    \end{NiceTabular}
    \caption{Complete four-stem MUSDB18-HQ metrics for Stem Fission (all in dB). Stage 1 uses single-pass base checkpoints (vocals/bass epoch 60, drums epoch 45); Final uses 3-pass curriculum MIMO. SIR/SAR/ISR follow \texttt{museval} standard (5 estimates). *Other is the residual $\text{mix} - (\text{vocals} + \text{drums} + \text{bass})$.}
    \label{tab:app_fourstem_full}
\end{table}

\paragraph{Why \emph{all four jointly} scores lower than \emph{each stem alone}.}
Inspecting released evaluation code reveals three distinct \texttt{museval} v0.4.1 window-dropping protocols, even though per-window SDR is identical in all of them: (1)~\textbf{each stem alone} (1 reference, 1 estimate, as in BSMamba2 and SubRoFormer; 14.97~dB avg for Stem Fission), dropping a window only when that stem's reference or estimate is silent; (2)~{\normalfont\ttfamily museval}\ \textbf{standard} (5 estimates via SiSEC 2018's \texttt{eval\_mus\_track}; 14.66~dB avg), scoring vocals against accompaniment and drums/bass/other jointly; and (3)~\textbf{all four jointly} (Demucs' \texttt{evaluate.py}, SFC-Locoformer; 14.48~dB avg), dropping a window whenever \emph{any} of the four stems is silent. Across all 12,446 one-second windows in MUSDB18-HQ test, \emph{each stem alone} drops only windows where that stem is silent (2,780 vocals, 918 drums, 1,852 bass, 389 other), whereas \emph{all four jointly} drops 3,907 windows (31\%). Those extra dropped windows are disproportionately sparse, high-SDR passages (median SDR of extra dropped vs.\ kept windows: vocals 18.93 vs.\ 14.55~dB, bass 17.20 vs.\ 15.25~dB, other 15.50 vs.\ 11.27~dB), shifting the 50-song median downward by $-0.75$~dB on vocals, $-0.43$~dB on bass, and $-0.78$~dB on other despite identical per-window SDR values.

\end{document}